\documentclass[9pt,twocolumn,a4paper]{extarticle}

\ifdefined\pdfminorversion\pdfminorversion=7\relax\fi
\usepackage[T1]{fontenc}
\usepackage[utf8]{inputenc}
\usepackage{times}
\usepackage{microtype}
\usepackage[
  a4paper,
  left=1.55cm,
  right=1.55cm,
  top=1.50cm,
  bottom=1.70cm,
  columnsep=0.60cm
]{geometry}

\usepackage{amsmath,amssymb,amsfonts,fix-cm}
\usepackage{graphicx}
\usepackage{booktabs}
\usepackage{multirow}
\usepackage{array}
\usepackage[table]{xcolor}
\usepackage{enumitem}
\usepackage[font=small,labelfont=bf,labelsep=period]{caption}
\usepackage[numbers,sort&compress]{natbib}
\usepackage{ragged2e}
\usepackage[hyphens]{url}
\usepackage{titlesec,flushend}
\let\hmrnormal\normalsize
\renewcommand{\normalsize}{\hmrnormal\fontsize{10}{12}\selectfont}
\normalsize

\definecolor{hmrpurple}{HTML}{275670}
\definecolor{hmrteal}{HTML}{0F766E}
\definecolor{hmrrow}{HTML}{EAF3F4}
\definecolor{hmrsubhead}{HTML}{F1F5F9}
\definecolor{hmrlink}{HTML}{0F535D}
\definecolor{hmrmuted}{HTML}{64748B}

\usepackage[
  colorlinks=true,
  linkcolor=hmrlink,
  citecolor=hmrpurple,
  urlcolor=hmrteal,
  bookmarksnumbered=true,
  pdftitle={HMR-GPT: Agentic Human Motion Refinement from Monocular Videos},
  pdfauthor={Jiachen Zeng, Jingcheng Zheng, Linxin Zhang, Dinglong Fang, Xiao-Xiao Long}
]{hyperref}

\titleformat{\section}{\fontsize{12}{14}\selectfont\bfseries\raggedright}{\thesection}{0.55em}{}
\titlespacing*{\section}{0pt}{1.55ex plus 0.35ex minus 0.2ex}{0.55ex plus 0.15ex}
\titleformat{\subsection}{\fontsize{10.5}{12.4}\selectfont\bfseries\raggedright}{\thesubsection}{0.45em}{}
\titlespacing*{\subsection}{0pt}{1.12ex plus 0.25ex minus 0.15ex}{0.5ex plus 0.1ex}

\DeclareCaptionFont{hmrfig}{\fontsize{8.8}{10.4}\selectfont}
\newcounter{hmralgorithm}
\newcommand{\para}[1]{\par\addvspace{0.38em}\noindent\textbf{#1}\;}
\newcommand{\oursrow}{\noalign{\vbox to 0pt{\color{hmrrow}%
  \hrule width \textwidth height \hmrrowheight\vss}}}

\newcommand{\hmrgraphic}[2][0.48\textheight]{%
  \includegraphics[width=\linewidth,height=#1,keepaspectratio]{#2}}

\begin{document}
\raggedbottom

\twocolumn[{%
  \begin{center}
    {\fontsize{15}{18}\selectfont\bfseries HMR-GPT: Agentic Human Motion Refinement from Monocular Videos\par}
    \vspace{0.80em}
    {\normalsize
      Jiachen Zeng$^{*}$\qquad
      Jingcheng Zheng$^{*}$\qquad
      Linxin Zhang$^{*}$\qquad
      Dinglong Fang\qquad
      Xiao-Xiao Long$^{\dagger}$ \\[0.28em]
      {\small Nanjing University}\qquad
      {\footnotesize $^{*}$Equal contribution \qquad $^{\dagger}$Corresponding author} \\[0.16em]
      {\small Project page: \href{https://nju3dv-humanoidgroup.github.io/HMR-GPT/}{\sffamily https://nju3dv-humanoidgroup.github.io/HMR-GPT/}}
    }\par
    \vspace{0.5235em}
    \hmrgraphic[0.45\textheight]{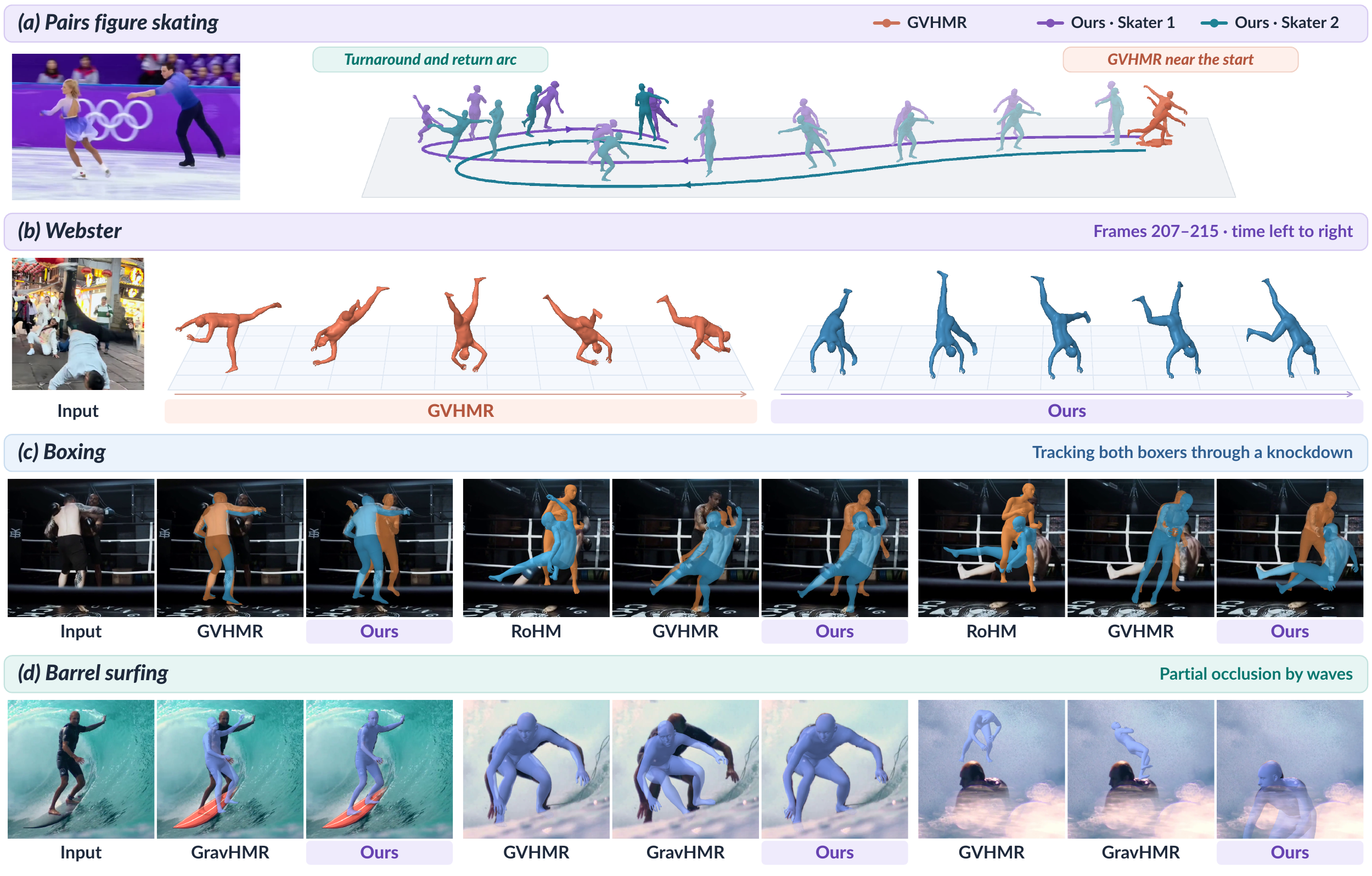}\par
    \captionof{figure}{\textbf{Agentic monocular human motion refinement across challenging real-world scenes.} (a)~Pairs figure skating: recovering the full long-range turnaround and return arc for both skaters where GVHMR collapses near the start. (b)~Webster (Frames~207--215): preserving coherent inverted body articulation and hand--ground support. (c)~Boxing: tracking both overlapping boxers through a knockdown. (d)~Barrel surfing: reconstructing coherent pose under wave occlusion.}
    \label{fig:teaser}
  \end{center}
  \vspace{0.18em}
}]

{\centering\normalsize\bfseries Abstract\par}\medskip
\vspace{-0.35em}
{\normalsize\noindent
A monocular human mesh estimate can match the image while drifting in world space. Occlusion and moving supports further complicate the choice of which motion parameters to correct. We present \textbf{HMR-GPT}, a multimodal agent that refines predictions from existing estimators. The agent compares video evidence with the reconstructed motion, identifies the affected joints or root parameters, and selects a separate time interval for each discrepancy. It then invokes geometric solvers and replays candidate motions against the video to verify edits and preserve reliable components.

Across TRAM, GVHMR, and GravHMR on EMDB-2 and RICH with ground-truth or estimated camera intrinsics, HMR-GPT reduces world-space joint error, root trajectory error, and jitter by $26.8\%$, $32.1\%$, and $67.0\%$ on average. It also improves local pose accuracy on 3DPW-PC and 3DPW-OC and reduces root trajectory error and jitter on the EMDB-2 and RICH occlusion subsets.
\par}
\vspace{0.35em}

\section{Introduction}
\label{sec:intro}

A reconstructed human motion sequence can match the person's 2D silhouette in every frame while steadily drifting away from the true path in a top-down view (Fig.~\ref{fig:teaser}). Conversely, when two people overlap, a wrist projection may deviate markedly from a 2D keypoint detection even though the 3D pose remains accurate, simply because the detector latched onto the partner. In monocular human motion recovery, the magnitude of a residual alone neither determines whether refinement is warranted nor identifies which parameter should be modified.

This creates two coupled challenges for motion refinement. First, the physical interpretation of an observation depends on the scene. Continuous world-space motion of a supporting foot may indicate foot skating, or it may indicate that the supporting surface itself is moving. Second, distinct error modes operate on different temporal scales. Occlusion-induced local pose mismatches may span only a few frames, whereas gradual heading drift may become apparent only across widely separated landmark passages. The two require different observations, optimization variables, and temporal scopes.

We introduce \textbf{HMR-GPT}, which places motions produced by diverse estimators within a unified agentic refinement framework. On the same video, one estimator may accurately recover turn timings while underestimating displacement, whereas another may preserve stride length while gradually drifting in heading. We decompose refinement into two coupled decisions. Before solving, the agent inspects contradictions between the current prediction and the source video to choose evidence, editable parameters, and temporal intervals. After solving, the agent replays candidate motions to verify whether the edit eliminates the original discrepancy while preserving previously reliable motion.

We systematically evaluate HMR-GPT on predictions from TRAM, GVHMR, and GravHMR across EMDB-2 and RICH. Although these three estimators adopt distinct motion representations and optimization strategies, HMR-GPT consistently improves their world-space motion under both ground-truth and estimated camera intrinsics. On EMDB-2, world-space joint position error and root trajectory error drop by an average of $30.0\%$ and $35.5\%$, respectively; on RICH, the two errors decrease by $23.6\%$ and $28.7\%$ on average. HMR-GPT reduces GVHMR's MPJPE by $31.4\%$--$32.6\%$ on 3DPW-PC and $11.5\%$--$12.0\%$ on 3DPW-OC. On the EMDB-2 and RICH occlusion subsets, GravHMR with HMR-GPT achieves the lowest W-MPJPE$_{100}$ under both camera settings.

The core design of HMR-GPT consists of four components:
\begin{itemize}[leftmargin=1.4em,itemsep=0.25em,topsep=0.35em]
  \item \textbf{Semantic Constraint Generation.} Selecting reliable observations and geometric constraints from person ownership, landmark correspondences, and support relations, and configuring solver parameters such as residual weights, candidate perturbation ranges, and decision thresholds.
  \item \textbf{Selective Parameter Refinement.} Restricting editable body motion parameters according to the attributed error source while protecting reliable local poses and root motion.
  \item \textbf{Adaptive Temporal Segmentation.} Determining error intervals and reliable boundary anchors independently per motion component, allowing multiple refinement scopes to overlap in time.
  \item \textbf{Segment-Wise Candidate Selection.} Combining source-video replay with geometric metrics to adjudicate candidates per segment and verifying downstream trajectories and contacts after composition.
\end{itemize}

\section{Related Work}
\label{sec:related}

\para{Pose under Occlusion.}When two people overlap, even a high-confidence wrist detection may belong to the wrong person. In methods that fit a parametric body model~\cite{loper2015smpl,pavlakos2019smplx} to image keypoints~\cite{bogo2016smplify,kolotouros2019spin}, such a mismatch can pull an otherwise accurate arm toward the partner. Methods for crowded scenes use spatial context and relative depth to distinguish nearby people~\cite{sun2021romp,sun2022bev,khirodkar2022ochmr}, while part attention and spatial prompts help localize the relevant image evidence~\cite{kocabas2021pare,wang2025prompthmr}. When a limb disappears, temporal context~\cite{kocabas2020vibe,choi2021tcmr} and learned motion priors~\cite{rempe2021humor,zhang2024rohm,qian2026moro} can constrain its path. HMR-GPT uses the wrist trajectory across the occlusion to decide what to change. If the track switches identities, the agent corrects the association and preserves the pose. If the track is consistent but the projected wrist misses the visible cuff after reappearance, it tests a local arm correction.

\para{World Motion and Contact.}A person who stays near the image center may still travel a long distance. Recovering that displacement requires separating camera motion from body motion~\cite{yuan2022glamr,ye2023slahmr}. One source of evidence is the scene. Background tracks constrain camera motion~\cite{teed2021droid,huang2025vipe}, and human geometry can help determine its scale~\cite{yang2025hac}. TRAM~\cite{wang2024tram} uses a metric camera trajectory to transform camera-space body estimates into world coordinates. A complementary source is the dynamics of the body~\cite{shin2024wham,wang2026duomo}. GVHMR~\cite{shen2024gvhmr} combines gravity-relative body orientation with predicted root velocity to recover a path. GravHMR~\cite{jin2026gravhmr} reconciles body and camera orientations in a shared gravity frame and anchors the path to the scene. During a camera pan with little parallax, rotation can remain reliable even as translation becomes uncertain. This motivates a separate decision about heading, which HMR-GPT can correct while preserving step lengths.

Temporal refinement also depends on which motion the observations constrain. HTD-Refine~\cite{wei2026htdrefine} uses estimated velocities and accelerations to recover motion detail. Scene and contact constraints help resolve ambiguous poses and reduce floating or penetration~\cite{hassan2019prox,zhang2025physrest}. Yet a foot planted on a skateboard can travel several meters in world coordinates. HMR-GPT checks which surface supports the foot and when contact begins and ends before imposing a stationarity constraint.

\para{Agents for Geometric Perception.}Language and vision models can supply interaction constraints for fitting human bodies~\cite{subramanian2025posepriors,dwivedi2025interactvlm} or use visual feedback to refine a mesh estimate~\cite{xu2025vlfeedback}. Tool-using agents can also choose which computation to run next based on intermediate results~\cite{yao2023react,lin2025chathuman}. We study which parts of a proposed correction to retain within a video. A heading update can improve a turn while shifting all subsequent positions. HMR-GPT therefore specifies editable components and time intervals before solving, then checks the composed trajectory against later landmark passages. It can revert the heading update while retaining an independently verified arm correction.

\begin{figure*}[t]
  \centering
  \hmrgraphic[0.44\textheight]{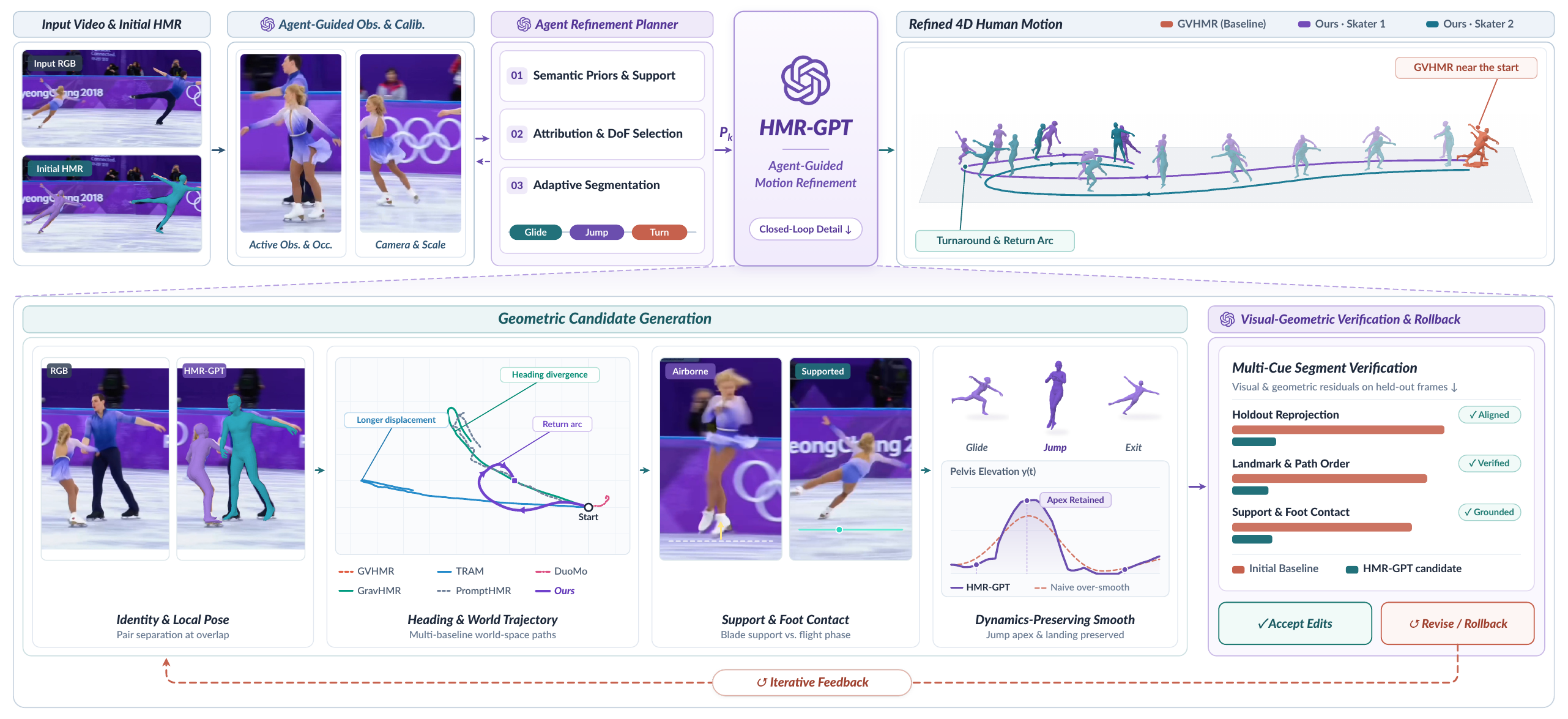}
  \caption{\textbf{Overview of HMR-GPT.} The agent selects observations, motion components, and time intervals for refinement. The verification panel illustrates how reprojection, landmark order, and contact inform the decision to accept, revise, or revert an edit.}
  \label{fig:overview}
\end{figure*}

\section{Method}
\setlength{\parskip}{2.7pt plus 0.35pt}
\setlength{\baselineskip}{12.18pt}
\setlength{\dbltextfloatsep}{17pt plus 2pt minus 2pt}
\label{sec:overview}

Given a monocular video and an initial human motion estimate, HMR-GPT outputs refined body poses and world-space trajectories (Fig.~\ref{fig:overview}). Within the same frame, local pose may be accurate while global motion has already drifted. We therefore define the basic unit of refinement as a \textbf{motion component over a specific temporal interval}.

\para{Motion Representation.}We unify outputs from different estimators into local joint rotations, root orientation, and root translation, keeping body shape fixed during refinement. For estimators that output only camera-space meshes, we first fit a parametric body model~\cite{loper2015smpl,pavlakos2019smplx} and then recover world motion via camera calibration. Every refinement run uses the estimator's own raw prediction as its reference baseline.

\para{Shared Operators and Agent Decisions.}For each video, a multimodal agent (GPT-6~Astra) writes and runs a script that selects observations, intervals, editable components, residuals, weights, and thresholds. All scripts use the same camera estimation, forward kinematics, HTD-Refine, and inverse kinematics operators. The agent compares candidate replays with the video to accept, re-solve, or revert edits (Algorithm~\ref{alg:hmr_loop}). Final smoothing has fixed strength across sequences.

\subsection{Agent-Guided Constraint and Parameter Selection}
\label{sec:planning}
\label{sec:overview_adapt}
\label{sec:plan_priors}
\label{sec:plan_attribution}

\para{Semantic Constraints and Program Parameters.}Semantic constraints encompass how the agent selects observations, constructs geometric constraints, and configures solver parameters from video evidence. Under multi-person overlap, the agent tracks limb motion across occlusion and down-weights keypoints with ambiguous ownership. If a wrist projection deviates from the visible cuff while the shoulder still agrees with the silhouette, the agent increases the shoulder rotation penalty and sets distinct depth perturbation ranges for the wrist (Appendix~\ref{sec:app_arm_fit}).

Support relations govern the contact reference frame and activation conditions. When feet rest on static ground, the solver constrains supporting feet in world coordinates; when feet travel on a moving skateboard, it constrains foot soles relative to the deck. If the skateboard's motion cannot be reliably recovered, the agent disables ground-stationarity constraints over that segment.

\para{Error Attribution and Body Parameter Selection.}The agent checks local pose against keypoints and silhouettes, and world motion against scene landmarks and support relations. If the subject passes fixed landmarks while the predicted pelvis stays in place, the agent flags the root trajectory even when the pose reprojects correctly. It checks camera tracking before assessing heading and scale separately. If the pose agrees with independent image evidence, the agent down-weights conflicting detections. If a pose error is confined to one limb, it unlocks only that chain's rotations.

\subsection{Adaptive Temporal Segmentation}
\label{sec:plan_segmentation}

A joint may recover as soon as an occlusion ends while heading error continues to grow. The agent traces residuals forward and backward from occlusions, turns, and support changes. For each component it anchors the error interval at the nearest reliable frames. Intervals may overlap. If only the endpoints are verifiable, it retains several candidate paths.

\begin{figure*}[t]
  \centering
  \hmrgraphic[0.455\textheight]{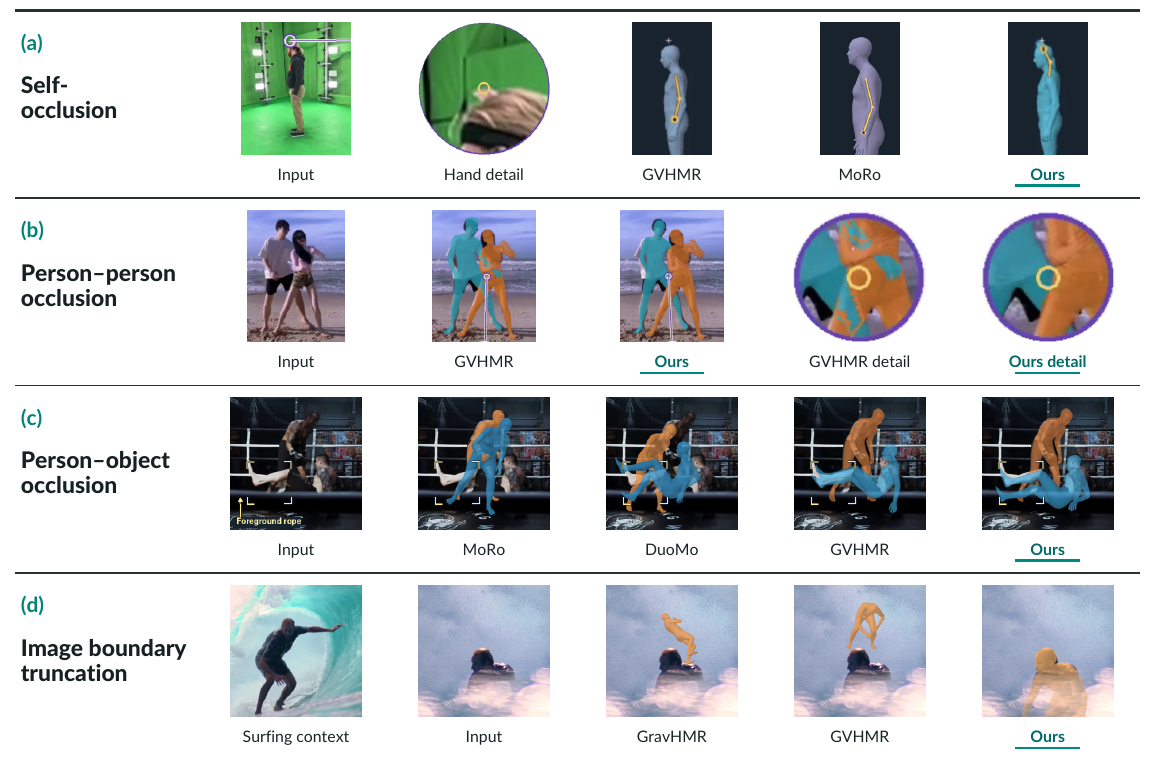}
  \caption{\textbf{Qualitative refinement across four occlusion categories.} The examples compare baseline and refined poses under (a)~self-occlusion, (b)~person--person occlusion, (c)~person--object occlusion, and (d)~image boundary truncation.}
  \label{fig:occ_qual}
\end{figure*}

\para{Refinement Plan.}For each discrepancy $k$, the agent defines
\begin{equation}
  \mathcal{P}_k =
  \big(\mathcal{O}_k,\,\mathcal{C}_k,\,\Theta_k^{\mathrm{opt}},\,
  \mathcal{I}_k,\,\mathcal{A}_k,\,\mathcal{M}_k^{\mathrm{keep}}\big).
  \label{eq:plan}
\end{equation}
On $\mathcal{I}_k$, the solver updates $\Theta_k^{\mathrm{opt}}$ using observations $\mathcal{O}_k$ and constraints $\mathcal{C}_k$. Anchors $\mathcal{A}_k$ maintain boundary continuity, and $\mathcal{M}_k^{\mathrm{keep}}$ identifies motion to preserve. Each candidate $\phi_{k,j}\in\Phi_k$ specifies a geometric hypothesis and solver settings. For example, $\Theta_k^{\mathrm{opt}}$ determines whether the shoulder can rotate, and $\phi_{k,j}$ sets its rotation penalty. Only verified edits within $\mathcal{P}_k$ are committed.

\par\addvspace{5pt}\noindent\begin{minipage}{\columnwidth}
  \refstepcounter{hmralgorithm}\label{alg:hmr_loop}
  \hrule height 0.8pt\relax\vspace{3pt}
  \noindent\fontsize{8.7}{10}\selectfont\textbf{Algorithm \thehmralgorithm\quad Agent-Guided Closed-Loop Motion Refinement}\par
  \vspace{2pt}\hrule height 0.4pt\relax\vspace{3pt}
  \fontsize{7.5}{8.65}\selectfont\RaggedRight
  \setlength{\parskip}{0pt}
  \textbf{Input}\quad Video $V$, initial motion $X_0$, auxiliary observations $O$, verification budget $B$\\
  \textbf{Output}\quad Refined motion $X$ and per-interval accept/rollback records
  \begin{enumerate}[label=\arabic*.,leftmargin=1.8em,labelsep=0.55em,
                    topsep=2pt,itemsep=0.35pt,parsep=0pt]
    \item $X\gets X_0$, $k\gets 0$; verify identities, source frames, and coordinate frames
    \item $Q\gets$ component--interval pairs where $X_0$ conflicts with image observations, camera geometry, scene-relative motion, or support relations
    \item \textbf{while} $Q\ne\varnothing$ \textbf{and} $k<B$ \textbf{do}
    \item \hspace*{1em}$k\gets k+1$; pop one item from $Q$ and inspect relevant source frames
    \item \hspace*{1em}Agent specifies $\mathcal{P}_k$, writes solver script, and configures $\Phi_k$
    \item \hspace*{1em}Execute script using shared operators on each $\phi_{k,j}$ to obtain $Y_{k,j}$
    \item \hspace*{1em}Replay $X_0$, $X$, and candidates $Y_{k,j}$ on identical source frames
    \item \hspace*{1em}$D_k\gets$ agent selects a candidate or retains baseline per interval/component
    \item \hspace*{1em}Compose trial motion from $D_k$; check holdout frames, boundaries, and downstream landmarks
    \item \hspace*{1em}Write only verified components to $X$ and log decision evidence
    \item \hspace*{1em}If new evidence can resolve remaining conflicts, re-enqueue affected items in $Q$
    \item \textbf{end while}
    \item \textbf{return} motion after one fixed-strength smoothing pass and decision logs
  \end{enumerate}
  \hrule height 0.8pt\relax
\end{minipage}\par\addvspace{4pt}

\begin{figure*}[t]
  \centering
  \hmrgraphic[0.33\textheight]{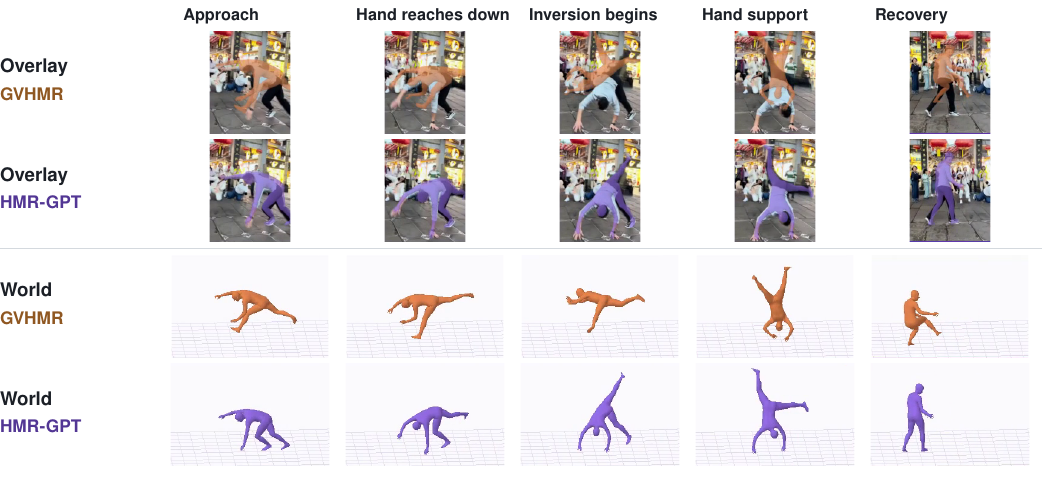}
  \caption{\textbf{Webster sequence.} Image overlays (top) and world-space reconstructions (bottom) compare GVHMR and HMR-GPT through approach, reach, inversion, hand support, and recovery.}
  \label{fig:webster_qual}
\end{figure*}

\subsection{Constrained Candidate Motion Generation}
\label{sec:geometry}
\label{sec:geo_pose}
\label{sec:geo_camera}
\label{sec:geo_heading}
\label{sec:geo_contact}

\para{Identity Verification and Local Pose Refinement.}Occlusion refinement (Fig.~\ref{fig:occ_qual}) starts only when observations conflict. The agent first inspects the source video to identify the occlusion type and designate holdout frames for verification, then compares predictions against per-person masks and 2D keypoints~\cite{ravi2024sam2,xu2022vitpose}. Identity swaps are resolved via track re-association. For local pose deviations, the solver interpolates 2D joint projection offsets across reliable anchor frames and fits affected kinematic chains per frame: under self-occlusion, the agent tracks along the ipsilateral chain and retains multiple depth candidates when depth is ambiguous; under person--person occlusion, individuals are solved separately before joint conflict resolution under the shared camera; under object occlusion, constraints are derived from occluder edges and visible contact spans; under image boundary truncation, spurious border-snapped 2D detections are rejected and out-of-frame joints are inferred from pre-/post-exit full poses, visible proximal limbs, and action semantics (Appendix~\ref{sec:app_occ}).

\para{Agent-Guided Scene Calibration.}When camera parameters are incomplete, the agent selects static visual references recognizable across frames while excluding moving foregrounds. Geometric tools estimate camera poses~\cite{schonberger2016colmap,huang2025vipe} and calibrate focal length and gravity direction when intrinsics are uncertain~\cite{veicht2024geocalib}. The agent assesses camera translation reliability from background parallax and compares metric scale estimates across multiple footfalls using supporting-foot-to-surface geometry; if unstable, it falls back to fixed scene landmarks with known physical dimensions (Appendix~\ref{sec:app_calib}). When rotation, translation, and scale are all reliable, the solver transforms camera-space pelvis positions into world space to form a root translation candidate. When only rotation is reliable, the agent unlocks heading refinement alone while preserving original step lengths.

\begin{figure*}[t]
  \centering
  \hmrgraphic[0.46\textheight]{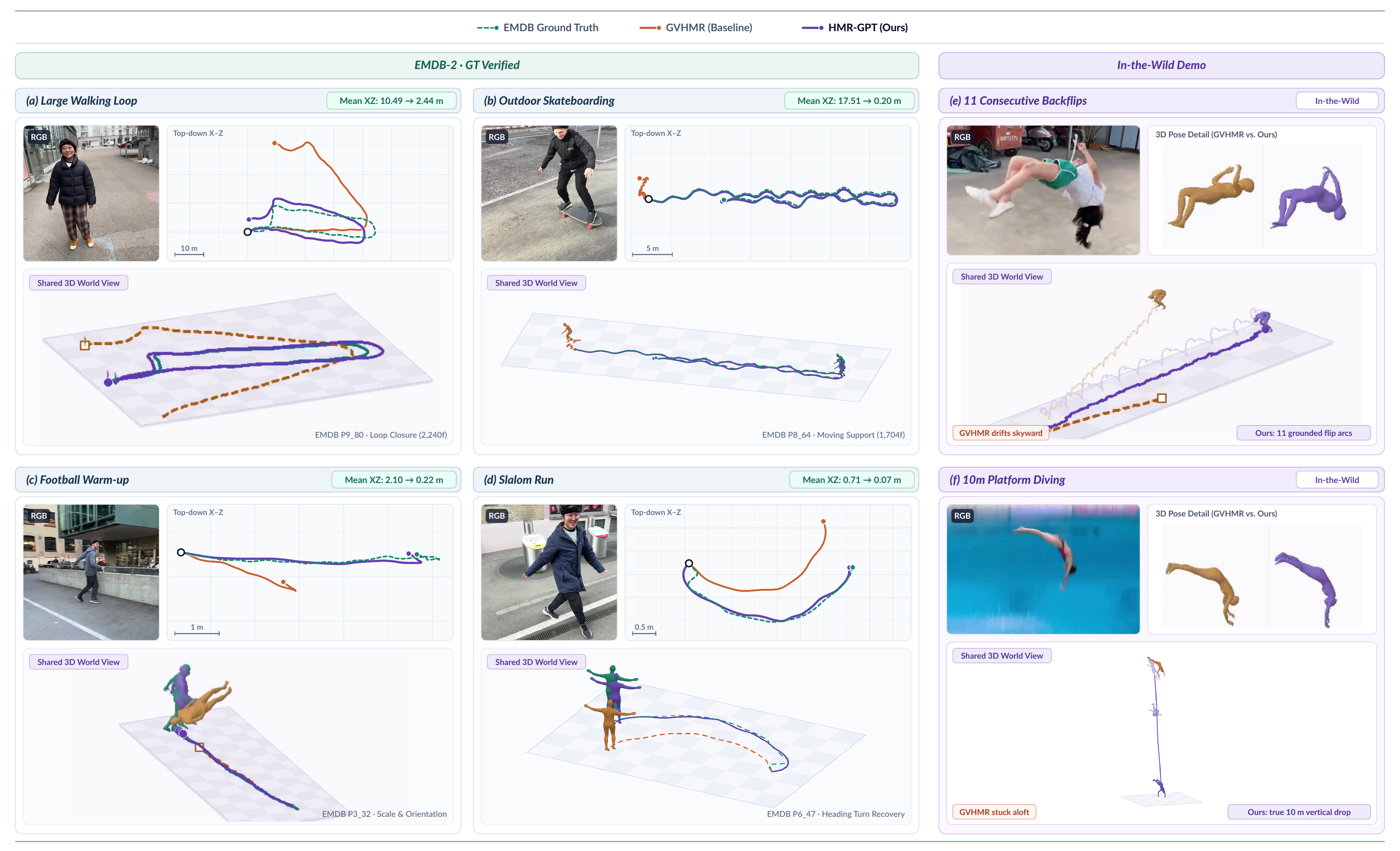}
  \caption{\textbf{Qualitative comparison of world-space trajectories and complex motions.} (a)--(d)~Top-down and 3D views compare GVHMR and HMR-GPT with EMDB-2 ground truth for walking, skateboarding, football warm-up, and slalom running. (e)--(f)~In-the-wild reconstructions of 11 consecutive backflips and a 10\,m platform dive.}
  \label{fig:main_qual}
\end{figure*}

\begin{samepage}
\para{Heading Drift Estimation and Interval Selection.}Baseline camera rotation is obtained either directly from the initial estimator or inferred from the relative root orientation of the same body between camera and world coordinates; if no independent baseline rotation is available, this candidate is skipped. After aligning the vertical axis $\mathbf{g}$ and initial heading of the baseline and scene cameras, let $\mathbf{u}_t$ and $\mathbf{v}_t$ denote their horizontal forward unit vectors at frame $t$. The signed heading difference from baseline to scene camera is
\begin{equation}
  \Delta\psi_t = \operatorname{atan2}\!\left(
  \mathbf{g}^{\top}(\mathbf{u}_t \times \mathbf{v}_t),\,
  \mathbf{u}_t^{\top}\mathbf{v}_t\right).
  \label{eq:yaw_diff}
\end{equation}
\par\end{samepage}
We unwrap the phase of $\Delta\psi_t$, apply temporal smoothing weighted by background tracking reliability, and subtract the smoothed reference-frame offset to obtain the slowly varying heading drift. If abrupt angular jumps coincide with background tracking loss, the agent first reconstructs piecewise camera references. For persistent drift, the agent determines the correction interval from landmark passages and genuine subject turns, generating both global and piecewise candidates from the same per-frame curve---where the piecewise candidate vanishes outside $\mathcal{I}_k$ and blends smoothly across reliable boundaries.

\begin{samepage}
Let $\tilde{\psi}_t$ denote a candidate's heading correction angle at frame $t$ and $\mathbf{p}_t$ the initial pelvis position. For each step from frame $\tau$ to $\tau+1$, we take the midpoint angle $\bar{\psi}_\tau=(\tilde{\psi}_\tau+\tilde{\psi}_{\tau+1})/2$ and integrate from the shared origin:
\begin{equation}
  \hat{\mathbf{p}}_t = \mathbf{p}_{t_0} +
  \sum_{\tau=t_0}^{t-1}\mathbf{R}_{\mathbf{g}}(\bar{\psi}_\tau)
  (\mathbf{p}_{\tau+1}-\mathbf{p}_{\tau}).
  \label{eq:yaw_integ}
\end{equation}
Simultaneously, the frame-$t$ root orientation matrix is left-multiplied by $\mathbf{R}_{\mathbf{g}}(\tilde{\psi}_t)$. This preserves horizontal step lengths and vertical displacements, isolating the effect of heading on the reconstructed path (Appendix~\ref{sec:app_world}).
\par\end{samepage}

\para{Support Relations and Foot Contact Refinement.}In the Webster sequence (Fig.~\ref{fig:webster_qual}), support shifts from the feet to the hands during inversion. Following HTD-Refine~\cite{wei2026htdrefine}, we apply stationary-contact root constraints and end-effector inverse kinematics~\cite{shen2024gvhmr} conditioned on the inferred support relation. The agent estimates local support elevation along the path: when both feet and the pelvis float together, root height is adjusted; when one foot is properly grounded, only the anomalous contralateral leg chain is modified.

\subsection{Segment-Wise Verification and Candidate Selection}
\label{sec:verification}
\label{sec:overview_feedback}
\label{sec:ver_evidence}
\label{sec:ver_select}
\label{sec:ver_rollback}

\para{Selecting Verification Evidence.}The agent first identifies time spans where candidates diverge most strongly, then selects observations capable of discriminating among them. Local pose is verified via silhouette and joint reprojection on holdout frames and limb reappearance frames. Because candidates in Eq.~\eqref{eq:yaw_integ} share identical step lengths, heading candidates are adjudicated using turn timings, landmark passage ordering, and relative positions. When travel direction is supported while metric scale remains ambiguous, the agent retains the corrected heading together with the original stride lengths.

\para{Candidate Composition and Plan Revision.}The agent favors the minimal edit that explains the original discrepancy while preserving $\mathcal{M}_k^{\mathrm{keep}}$. Because a local heading edit alters subsequent world positions even after the correction angle returns to zero, the solver re-integrates root translation after composition and the agent re-checks downstream landmarks, boundaries, and foot contacts. If endpoint placement improves at the expense of a premature turn, the agent rolls back that heading edit, updates the interval and anchors using the turn timing observed in the video, and retains all other verified components.

\para{Verification Budget and Stopping Criteria.}In Algorithm~\ref{alg:hmr_loop}, $B$ bounds the number of verification rounds per video, where generating and comparing one candidate set for a single error item counts as one round. Each round samples source frames, joint-reprojection overlays, and top-down world trajectories where candidates diverge, adapting the frame count to event span and visibility. Verification for an item terminates once no additional evidence can separate competing candidates; when the queue empties or $B$ is reached, the most recent verified motion is retained. Parameter provenance and segment-wise decision records are detailed in Appendix~\ref{sec:app_tools}, especially Section~\ref{sec:app_decisions}.

\begin{table*}[t]
  \centering
  \caption{\textbf{Motion refinement on EMDB-2 and RICH.} Lower is better for all metrics. Best and second-best results within each group are shown in \textbf{bold} and \underline{underlined}, respectively.}
  \label{tab:motion}\label{tab:emdb}\label{tab:rich}
  \begingroup
  \fontsize{7.9pt}{9.6pt}\selectfont
  \setlength{\tabcolsep}{1.22pt}
  \renewcommand{\arraystretch}{1.14}
  \edef\hmrrowheight{\the\dimexpr\arraystretch\baselineskip\relax}
  \setlength{\aboverulesep}{1.4pt}\setlength{\belowrulesep}{1.4pt}
  \begin{tabular*}{\textwidth}{@{\extracolsep{\fill}}llrrrrrrr@{\hskip 7pt}rrrrrrr@{}}
    \toprule
    \multicolumn{2}{@{}l}{\textbf{(a) Ground-Truth Intrinsics}} &
    \multicolumn{7}{c}{\textbf{EMDB-2}} &
    \multicolumn{7}{c@{}}{\textbf{RICH}} \\
    \cmidrule(lr){3-9}\cmidrule(l){10-16}
    Estimator & Refinement & \textbf{W} & \textbf{WA} & \textbf{RTE} & \textbf{FS} & \textbf{Jit.} & \textbf{Float} & \textbf{Pen.} & \textbf{W} & \textbf{WA} & \textbf{RTE} & \textbf{FS} & \textbf{Jit.} & \textbf{Float} & \textbf{Pen.} \\
    \midrule[0.38pt]
    TRAM & Raw & 215.20 & 75.01 & 1.374 & 10.92 & 18.11 & \underline{1256.22} & 170.58 & 154.787 & 97.187 & 2.254 & 11.483 & 14.328 & 8.010 & 97.669 \\
     & HTD & \underline{189.47} & \underline{66.32} & \underline{1.313} & 6.75 & \underline{6.00} & 1265.28 & 164.95 & 126.373 & 78.688 & \underline{1.980} & \underline{6.402} & \underline{3.529} & \textbf{6.154} & 90.926 \\
     & HTD + PP & 262.40 & 106.69 & 2.180 & \textbf{4.09} & 8.55 & 1902.66 & \textbf{49.43} & \underline{116.412} & \underline{74.133} & 2.344 & \textbf{2.947} & 4.503 & 26.756 & \textbf{58.210} \\
    \oursrow & \textbf{HMR-GPT} & \textbf{165.91} & \textbf{61.22} & \textbf{1.139} & \underline{6.26} & \textbf{4.09} & \textbf{429.39} & \underline{133.13} & \textbf{105.041} & \textbf{67.890} & \textbf{1.500} & 7.044 & \textbf{2.905} & \underline{7.093} & \underline{68.024} \\
    \midrule[0.28pt]
    GVHMR & Raw & 280.27 & 111.87 & 2.079 & \textbf{3.62} & 16.44 & \underline{738.06} & \underline{129.33} & 127.655 & 80.930 & 2.444 & \underline{3.655} & 21.932 & 11.186 & 105.815 \\
     & HTD & \underline{185.12} & \textbf{65.02} & \underline{1.352} & 5.29 & \underline{6.29} & 1246.79 & 179.30 & \underline{120.958} & \underline{73.032} & \underline{2.208} & 5.387 & \underline{3.736} & \textbf{3.073} & \underline{97.789} \\
    \oursrow & \textbf{HMR-GPT} & \textbf{181.43} & \underline{65.56} & \textbf{1.181} & \underline{3.93} & \textbf{4.80} & \textbf{219.13} & \textbf{60.87} & \textbf{93.834} & \textbf{60.953} & \textbf{1.377} & \textbf{3.506} & \textbf{2.524} & \underline{4.553} & \textbf{63.662} \\
    \midrule[0.28pt]
    GravHMR & Raw & \underline{156.79} & \underline{56.83} & \underline{1.280} & 5.08 & \underline{7.28} & \underline{230.13} & 122.32 & 105.587 & 66.053 & 1.952 & 4.793 & \underline{3.522} & \textbf{3.011} & 108.365 \\
     & PP & 228.31 & 97.38 & 1.850 & \textbf{2.95} & 8.21 & 505.64 & \textbf{61.19} & \underline{97.432} & \underline{62.536} & \underline{1.839} & \textbf{2.137} & 3.833 & 19.292 & \textbf{56.065} \\
    \oursrow & \textbf{HMR-GPT} & \textbf{127.62} & \textbf{48.35} & \textbf{0.941} & \underline{4.28} & \textbf{4.27} & \textbf{212.14} & \underline{100.49} & \textbf{83.574} & \textbf{55.459} & \textbf{1.386} & \underline{4.027} & \textbf{1.949} & \underline{3.355} & \underline{74.777} \\
    \midrule[0.75pt]
    \addlinespace[1.8pt]
    \multicolumn{2}{@{}l}{\textbf{(b) Estimated Intrinsics}} &
    \multicolumn{7}{c}{\textbf{EMDB-2}} &
    \multicolumn{7}{c@{}}{\textbf{RICH}} \\
    \cmidrule(lr){3-9}\cmidrule(l){10-16}
    Estimator & Refinement & \textbf{W} & \textbf{WA} & \textbf{RTE} & \textbf{FS} & \textbf{Jit.} & \textbf{Float} & \textbf{Pen.} & \textbf{W} & \textbf{WA} & \textbf{RTE} & \textbf{FS} & \textbf{Jit.} & \textbf{Float} & \textbf{Pen.} \\
    \midrule[0.38pt]
    TRAM & Raw & 517.17 & 115.01 & 5.361 & 18.03 & 18.54 & \underline{187.70} & 6293.51 & 166.651 & 103.389 & 2.602 & 12.414 & 14.468 & 8.276 & 96.574 \\
     & HTD & 495.55 & \underline{108.71} & 5.362 & 14.21 & \underline{6.55} & 193.01 & 6288.14 & 135.961 & 83.452 & \underline{2.313} & \underline{6.910} & \underline{3.592} & \textbf{6.195} & 88.848 \\
     & HTD + PP & \underline{334.83} & 117.68 & \underline{4.084} & \textbf{4.37} & 9.82 & 593.40 & \textbf{1041.81} & \underline{114.589} & \underline{73.656} & 2.332 & \textbf{2.981} & 4.524 & 27.494 & \textbf{56.532} \\
    \oursrow & \textbf{HMR-GPT} & \textbf{212.80} & \textbf{73.93} & \textbf{2.032} & \underline{5.76} & \textbf{4.11} & \textbf{121.82} & \underline{1682.86} & \textbf{114.360} & \textbf{73.170} & \textbf{1.805} & 7.654 & \textbf{3.110} & \underline{6.700} & \underline{66.616} \\
    \midrule[0.28pt]
    GVHMR & Raw & \underline{274.29} & \underline{109.50} & \underline{2.040} & \textbf{3.42} & 16.26 & 756.93 & \underline{109.47} & \underline{127.357} & \underline{80.953} & \underline{2.495} & \textbf{3.748} & 22.452 & 10.376 & 111.384 \\
     & HTD & 445.55 & 144.92 & 2.908 & 11.77 & \underline{6.28} & \underline{427.35} & 172.28 & 172.213 & 92.053 & 3.823 & 6.827 & \underline{3.835} & \underline{9.374} & \underline{102.033} \\
    \oursrow & \textbf{HMR-GPT} & \textbf{205.87} & \textbf{74.02} & \textbf{1.302} & \underline{3.78} & \textbf{4.70} & \textbf{349.15} & \textbf{41.96} & \textbf{112.645} & \textbf{68.674} & \textbf{2.238} & \underline{3.878} & \textbf{2.939} & \textbf{5.203} & \textbf{62.747} \\
    \midrule[0.28pt]
    GravHMR & Raw & \underline{156.74} & \underline{56.81} & \underline{1.278} & 5.08 & \underline{7.27} & \underline{230.71} & 122.01 & 110.273 & 67.431 & 2.010 & 4.845 & \underline{3.526} & \underline{3.897} & 111.001 \\
     & PP & 228.56 & 97.44 & 1.849 & \textbf{2.94} & 8.20 & 501.91 & \textbf{61.28} & \underline{97.947} & \underline{62.693} & \underline{1.840} & \textbf{2.147} & 3.835 & 19.360 & \textbf{55.787} \\
    \oursrow & \textbf{HMR-GPT} & \textbf{126.70} & \textbf{47.85} & \textbf{0.921} & \underline{4.24} & \textbf{4.26} & \textbf{217.01} & \underline{97.46} & \textbf{88.996} & \textbf{56.805} & \textbf{1.508} & \underline{3.954} & \textbf{1.913} & \textbf{3.845} & \underline{75.686} \\
    \bottomrule
  \end{tabular*}
  \par\smallskip
  \begin{minipage}{\textwidth}
  \footnotesize\raggedright
  W and WA denote W-MPJPE$_{100}$ and WA-MPJPE$_{100}$. Both metrics as well as Float (foot floating) and Pen.\ (ground penetration) are in mm; RTE is in \%; FS is in mm/frame.
  Jit.\ denotes Jitter, reported as mean world-space joint jerk ($\mathrm{m/s^3}$) divided by 10 following GVHMR. HTD denotes HTD-Refine and PP denotes GVHMR post-processing. Shaded rows highlight HMR-GPT.
  \end{minipage}
  \endgroup
\end{table*}

\begin{table}[!t]
  \centering
  \caption{\textbf{Comparison with state-of-the-art methods on EMDB-2.} Each baseline row cites the paper and table reporting its results. Shading marks the three lowest distinct values in each column, from darkest to lightest. Ties share the same shade.}
  \label{tab:emdb_literature}
  \begingroup
  \setlength{\tabcolsep}{2.1pt}
  \renewcommand{\arraystretch}{1.06}
  \resizebox{\linewidth}{!}{%
  \begin{tabular}{@{}lccccc@{}}
  \toprule
   & WA- & W- & & & \\[-1pt]
  Method & MPJPE$_{100}\downarrow$ & MPJPE$_{100}\downarrow$ & RTE$\downarrow$ & Jitter$\downarrow$ & FS$\downarrow$ \\
  \midrule
  WHAM~\cite[Tab.~3]{shin2024wham} & 135.6 & 354.8 & 6.0 & 22.5 & 4.4 \\
  GVHMR~\cite[Tab.~1]{shen2024gvhmr} & 111.0 & 276.5 & 2.0 & 16.7 & \cellcolor[HTML]{A9D2D0}3.5 \\
  TRAM~\cite[Tab.~3]{wang2024tram} & 76.4 & 222.4 & 1.4 & \textendash{} & \textendash{} \\
  PromptHMR-Video~\cite[Tab.~4]{wang2025prompthmr} & 71.0 & 216.5 & 1.3 & 16.3 & \cellcolor[HTML]{A9D2D0}3.5 \\
  GVHMR + HTD-Refine~\cite[Tab.~1]{wei2026htdrefine} & 69.2 & 192.4 & 1.5 & \cellcolor[HTML]{CFE6E5}7.2 & 5.7 \\
  DuoMo~\cite[Tab.~4]{wang2026duomo} & \cellcolor[HTML]{E8F2F2}67.6 & \cellcolor[HTML]{E8F2F2}171.6 & \cellcolor[HTML]{CFE6E5}1.2 & 8.7 & \cellcolor[HTML]{CFE6E5}3.7 \\
  GravHMR~\cite[Tab.~A3]{jin2026gravhmr} & \cellcolor[HTML]{CFE6E5}57.4 & \cellcolor[HTML]{CFE6E5}154.1 & \cellcolor[HTML]{E8F2F2}1.29 & \cellcolor[HTML]{E8F2F2}8.4 & 5.2 \\
  \midrule
  GravHMR + HMR-GPT & \cellcolor[HTML]{A9D2D0}48.4 & \cellcolor[HTML]{A9D2D0}127.6 & \cellcolor[HTML]{A9D2D0}0.94 & \cellcolor[HTML]{A9D2D0}4.3 & \cellcolor[HTML]{E8F2F2}4.3 \\
  \bottomrule
  \end{tabular}%
  }
  \par\smallskip
  \parbox{\linewidth}{\scriptsize\raggedright The last row reports our refined GravHMR results from Table~\ref{tab:motion}(a) with the same units. Dashes indicate metrics omitted from the cited table.}
  \endgroup
\end{table}

\begin{table*}[p]
  \centering\captionsetup{font=small,skip=7pt}
  \caption{\textbf{Local pose on 3DPW-PC (6 clips) and 3DPW-OC (23 sequences).} Lower is better. \textbf{Best} and \underline{second best} per setting.}
  \label{tab:occlusion_3dpw}\label{tab:occlusion}
  \begingroup
  \fontsize{9pt}{13.05pt}\selectfont
  \setlength{\tabcolsep}{1.22pt}
  \renewcommand{\arraystretch}{1.00}
  \edef\hmrrowheight{\the\dimexpr\arraystretch\baselineskip\relax}
  \setlength{\aboverulesep}{1.1pt}\setlength{\belowrulesep}{1.1pt}
  \begin{tabular*}{\textwidth}{@{\extracolsep{\fill}}llrrrr@{\hskip 10pt}rrrr@{}}
    \toprule
    \multicolumn{2}{@{}l}{\textbf{(a) Calibrated}} & \multicolumn{4}{c}{\textbf{3DPW-PC}} & \multicolumn{4}{c@{}}{\textbf{3DPW-OC}} \\
    \cmidrule(lr){3-6}\cmidrule(l){7-10}
    Estimator & Refinement & \textbf{PA-MPJPE} & \textbf{MPJPE} & \textbf{PVE} & \textbf{Accel} & \textbf{PA-MPJPE} & \textbf{MPJPE} & \textbf{PVE} & \textbf{Accel} \\
    \midrule[0.38pt]
    RoHM~\cite{zhang2024rohm} & \textendash{} & 53.91 & 79.86 & 97.94 & 7.64 & 59.31 & 82.53 & 96.33 & 9.31 \\
    MoRo~\cite{qian2026moro} & \textendash{} & 40.77 & 70.35 & 85.58 & 4.79 & 39.11 & 64.10 & 75.50 & 5.50 \\
    PromptHMR-Video~\cite{wang2025prompthmr} & \textendash{} & 44.40 & 71.78 & 87.77 & 4.28 & 38.40 & 61.67 & 73.24 & 5.31 \\
    DuoMo~\cite{wang2026duomo} & \textendash{} & 32.91 & \underline{47.97} & \underline{58.88} & \underline{3.59} & 33.92 & 51.97 & 60.10 & \underline{4.45} \\
    TRAM~\cite{wang2024tram} & \textendash{} & \underline{32.65} & 48.18 & 60.09 & 6.18 & \underline{28.80} & 48.98 & \underline{56.68} & 6.81 \\
    \midrule[0.28pt]
    GVHMR~\cite{shen2024gvhmr} & Raw & 39.14 & 59.64 & 76.06 & 5.93 & 31.53 & \underline{47.89} & 58.33 & 6.08 \\
    \oursrow & \textbf{HMR-GPT} & \textbf{27.72} & \textbf{40.19} & \textbf{50.73} & \textbf{3.55} & \textbf{26.78} & \textbf{42.12} & \textbf{49.30} & \textbf{3.91} \\
    \midrule[0.75pt]
    \addlinespace[1pt]
    \multicolumn{2}{@{}l}{\textbf{(b) RGB-only}} & \multicolumn{4}{c}{\textbf{3DPW-PC}} & \multicolumn{4}{c@{}}{\textbf{3DPW-OC}} \\
    \cmidrule(lr){3-6}\cmidrule(l){7-10}
    Estimator & Refinement & \textbf{PA-MPJPE} & \textbf{MPJPE} & \textbf{PVE} & \textbf{Accel} & \textbf{PA-MPJPE} & \textbf{MPJPE} & \textbf{PVE} & \textbf{Accel} \\
    \midrule[0.38pt]
    RoHM & \textendash{} & 53.51 & 79.55 & 97.43 & 7.26 & 58.50 & 82.09 & 95.58 & 9.00 \\
    MoRo & \textendash{} & 40.69 & 70.45 & 85.53 & 4.77 & 38.77 & 64.15 & 75.46 & \underline{5.48} \\
    PromptHMR-Video & \textendash{} & 44.76 & 70.45 & 86.51 & \textbf{4.47} & 38.29 & 60.93 & 72.35 & 5.52 \\
    DuoMo & \textendash{} & 33.10 & 50.25 & 61.21 & \underline{4.48} & 30.39 & \underline{47.72} & \underline{54.82} & 5.64 \\
    TRAM & \textendash{} & \underline{32.55} & \underline{48.24} & \underline{60.10} & 6.26 & \underline{28.82} & 49.20 & 56.85 & 6.84 \\
    \midrule[0.28pt]
    GVHMR & Raw & 39.26 & 59.64 & 75.94 & 5.95 & 31.56 & 48.42 & 58.53 & 6.15 \\
    \oursrow & \textbf{HMR-GPT} & \textbf{27.43} & \textbf{40.90} & \textbf{51.30} & \underline{4.48} & \textbf{26.70} & \textbf{42.87} & \textbf{49.85} & \textbf{5.21} \\
    \bottomrule
  \end{tabular*}
  \par\smallskip
  \parbox{\textwidth}{\small\raggedright PA-MPJPE, MPJPE, and PVE are in mm. Accel is in $\mathrm{m/s^2}$. Shaded rows highlight HMR-GPT.}
  \endgroup
\end{table*}

\section{Experiments}
\label{sec:experiments}

\subsection{Experimental Setup}
\label{sec:exp_protocol}

\para{Datasets and Baselines.}We evaluate HMR-GPT on 25 moving-camera sequences from EMDB-2~\cite{kaufmann2023emdb} and 191 static-camera videos from RICH~\cite{huang2022rich}. Combining two datasets, three estimators, and two camera-intrinsic settings yields 12 experimental groups, with a single complete refinement pass executed from each estimator's raw predictions. Reported mean relative reductions are first computed against the raw prediction within each group and then averaged arithmetically across the reported groups. Due to camera pose and post-processing configurations, our reproduced GravHMR~\cite{jin2026gravhmr} numbers may differ slightly from the original paper.

\begin{samepage}
\para{Comparison Baselines.}For TRAM~\cite{wang2024tram}, we compare against applying HTD-Refine~\cite{wei2026htdrefine} alone or followed by GVHMR post-processing (PP). Because GVHMR~\cite{shen2024gvhmr} already includes PP and GravHMR reuses the HTD-Refine objective, we compare them against adding HTD-Refine and PP, respectively.
\par\end{samepage}

\para{Evaluation Metrics.}We follow the WHAM and GVHMR evaluation protocol~\cite{shin2024wham,shen2024gvhmr}. Valid frames in each video are partitioned sequentially into non-overlapping 100-frame windows, retaining any trailing segment shorter than 100 frames. W-MPJPE$_{100}$ estimates a similarity transform from the first two frames of each window, whereas WA-MPJPE$_{100}$ estimates it over all frames in the window; both compute mean joint position error over the full window. RTE rigidly aligns the predicted root trajectory to the reference trajectory with fixed scale and reports mean root position error divided by total reference path length (in \%).

Jitter measures world-space joint oscillation. Following GVHMR at $f=30\,\mathrm{Hz}$, third-order finite differences of world-space joint positions (in meters) are multiplied by $f^3$ to obtain jerk ($\mathrm{m/s^3}$), averaged in Euclidean norm across joints and frames, and divided by 10. Acceleration error (Accel) measures the difference between predicted and reference joint accelerations in $\mathrm{m/s^2}$.

Foot skating (FS) is measured as the mean per-frame displacement of predicted foot vertices whenever the reference foot vertex moves less than $1\,\mathrm{cm}$ between consecutive frames. Floating (Float) and penetration (Pen.) measure upward and downward vertical deviations of predicted foot soles relative to stationary reference foot soles, clamping opposite-sign deviations to zero before averaging. On EMDB-2, raw and refined predictions share the same vertical height offset, computed as the median reference-minus-raw pelvis height difference over the first 30 valid frames.

\begin{table*}[p]
  \centering\captionsetup{font=small,skip=7pt}
  \caption{\textbf{World motion and contact under occlusion on EMDB-2 and RICH.} Lower is better. \textbf{Best} and \underline{second best} per setting.}
  \label{tab:occ_world}
  \begingroup
  \fontsize{9pt}{13.05pt}\selectfont
  \setlength{\tabcolsep}{1.22pt}
  \renewcommand{\arraystretch}{1.00}
  \edef\hmrrowheight{\the\dimexpr\arraystretch\baselineskip\relax}
  \setlength{\aboverulesep}{1.1pt}\setlength{\belowrulesep}{1.1pt}
  \begin{tabular*}{\textwidth}{@{\extracolsep{\fill}}llrrrrr@{\hskip 10pt}rrrrr@{}}
    \toprule
    \multicolumn{2}{@{}l}{\textbf{(a) Calib.\ / GT $K$}} & \multicolumn{5}{c}{\textbf{EMDB-2 (13 sequences)}} & \multicolumn{5}{c@{}}{\textbf{RICH (30 views)}} \\
    \cmidrule(lr){3-7}\cmidrule(l){8-12}
    Estimator & Refinement & \textbf{W} & \textbf{WA} & \textbf{RTE} & \textbf{FS} & \textbf{Jit.} & \textbf{W} & \textbf{WA} & \textbf{RTE} & \textbf{FS} & \textbf{Jit.} \\
    \midrule[0.38pt]
    RoHM & \textendash{} & 313.97 & 122.08 & 1.327 & 12.89 & 51.63 & 209.39 & 122.38 & 2.829 & 11.73 & 25.41 \\
    MoRo & \textendash{} & 195.39 & 78.25 & 1.276 & 12.52 & 30.20 & 128.45 & 76.44 & 1.760 & 5.17 & 7.23 \\
    PromptHMR-Video & \textendash{} & 191.97 & 76.54 & 1.317 & 10.72 & 41.48 & 241.17 & 136.86 & 4.137 & 18.13 & 67.34 \\
    DuoMo & \textendash{} & 157.17 & 69.89 & \underline{0.945} & 3.67 & 7.70 & \underline{105.81} & \underline{70.45} & 2.162 & \textbf{2.89} & 4.99 \\
    \midrule[0.28pt]
    TRAM$^{*}$ & Raw & 207.11 & 77.44 & 1.571 & 10.17 & 18.04 & 181.48 & 109.12 & 2.415 & 13.46 & 17.65 \\
    \oursrow & \textbf{HMR-GPT} & 165.17 & 67.33 & 1.092 & 6.29 & \underline{4.06} & 146.00 & 92.49 & 1.951 & 9.52 & 3.75 \\
    \midrule[0.28pt]
    GVHMR$^{*}$ & Raw & 314.11 & 143.95 & 2.438 & \underline{3.39} & 15.98 & 129.30 & 82.72 & 2.184 & \underline{3.65} & 23.17 \\
    \oursrow & \textbf{HMR-GPT} & 161.70 & 64.80 & 1.047 & \textbf{3.34} & 4.12 & 118.28 & 75.49 & \textbf{1.551} & 4.51 & \underline{2.85} \\
    \midrule[0.28pt]
    GravHMR$^{*}$ & Raw & \underline{144.04} & \underline{60.68} & 1.208 & 4.52 & 8.16 & 118.14 & 71.17 & 1.983 & 5.57 & 3.75 \\
    \oursrow & \textbf{HMR-GPT} & \textbf{113.65} & \textbf{48.26} & \textbf{0.700} & 3.60 & \textbf{3.77} & \textbf{101.94} & \textbf{64.77} & \underline{1.569} & 4.95 & \textbf{2.05} \\
    \midrule[0.75pt]
    \addlinespace[1pt]
    \multicolumn{2}{@{}l}{\textbf{(b) RGB-only}} & \multicolumn{5}{c}{\textbf{EMDB-2 (13 sequences)}} & \multicolumn{5}{c@{}}{\textbf{RICH (30 views)}} \\
    \cmidrule(lr){3-7}\cmidrule(l){8-12}
    Estimator & Refinement & \textbf{W} & \textbf{WA} & \textbf{RTE} & \textbf{FS} & \textbf{Jit.} & \textbf{W} & \textbf{WA} & \textbf{RTE} & \textbf{FS} & \textbf{Jit.} \\
    \midrule[0.38pt]
    RoHM & \textendash{} & 311.49 & 121.75 & 1.317 & 12.74 & 51.52 & 266.18 & 139.75 & 4.529 & 14.30 & 27.88 \\
    MoRo & \textendash{} & 192.25 & 78.50 & 1.267 & 12.51 & 29.64 & 150.32 & 85.59 & 2.767 & 5.69 & 8.47 \\
    PromptHMR-Video & \textendash{} & 188.05 & 75.99 & 1.304 & 10.41 & 37.66 & 321.47 & 165.99 & 5.946 & 24.32 & 91.35 \\
    DuoMo & \textendash{} & 159.94 & 69.90 & \underline{1.021} & 3.69 & 7.65 & \underline{106.48} & 70.19 & 2.273 & \textbf{2.89} & 4.98 \\
    \midrule[0.28pt]
    TRAM & Raw & 412.75 & 114.47 & 4.240 & 12.32 & 18.17 & 202.39 & 119.00 & 2.922 & 14.84 & 17.86 \\
    \oursrow & \textbf{HMR-GPT} & 223.24 & 82.72 & 2.188 & 5.69 & 4.24 & 158.51 & 99.01 & 2.275 & 10.32 & 4.36 \\
    \midrule[0.28pt]
    GVHMR & Raw & 306.28 & 141.94 & 2.399 & \textbf{3.21} & 15.95 & 130.95 & 83.86 & 2.230 & \underline{3.75} & 23.54 \\
    \oursrow & \textbf{HMR-GPT} & 173.79 & 73.63 & 1.126 & \underline{3.31} & \underline{4.11} & 128.46 & 81.93 & 2.012 & 4.49 & \underline{3.30} \\
    \midrule[0.28pt]
    GravHMR & Raw & \underline{143.94} & \underline{60.64} & 1.204 & 4.52 & 8.15 & 115.21 & \underline{70.10} & \underline{1.884} & 5.48 & 3.74 \\
    \oursrow & \textbf{HMR-GPT} & \textbf{112.89} & \textbf{47.93} & \textbf{0.670} & 3.66 & \textbf{3.74} & \textbf{103.45} & \textbf{64.23} & \textbf{1.652} & 4.62 & \textbf{2.08} \\
    \bottomrule
  \end{tabular*}
  \par\smallskip
  \parbox{\textwidth}{\small\raggedright W, WA, RTE, FS, and Jit.\ follow Table~\ref{tab:motion}. $^{*}$GT $K$ with estimated camera motion on EMDB-2.}
  \endgroup
\end{table*}

\subsection{World Motion and Foot Contact}
\label{sec:exp_emdb}

\para{EMDB-2.}Figure~\ref{fig:main_qual} compares recovered trajectories with ground truth for four activities. Across all six groups in Table~\ref{tab:motion}, HMR-GPT achieves the lowest floating error and reduces W-MPJPE$_{100}$ by $18.6$--$58.9\%$. TRAM improves most with estimated intrinsics, from $517.17$ to $212.80\,\mathrm{mm}$. Foot skating decreases for TRAM and GravHMR but rises slightly for GVHMR in both settings.

\para{RICH.}\phantomsection\label{sec:exp_rich}We evaluate per view across 191 static-camera videos covering 50 action sequences (Table~\ref{tab:motion}, right). Across all six RICH groups, HMR-GPT achieves the lowest WA-MPJPE$_{100}$ and reduces W-MPJPE$_{100}$ by $11.6\%$ to $32.1\%$ relative to raw outputs. Foot skating improves in five of the six groups, rising slightly only for GVHMR under estimated intrinsics (from $3.748$ to $3.878\,\mathrm{mm/frame}$).

\begingroup\spaceskip=0.25em plus 0.20em minus 0.08em\relax
\para{Robustness to Camera Intrinsics.}HMR-GPT achieves the lowest W-MPJPE$_{100}$, RTE, and jitter in all 12 groups. On EMDB-2 with estimated intrinsics, HTD-Refine raises GVHMR's W-MPJPE$_{100}$ from $274.29$ to $445.55\,\mathrm{mm}$, while HMR-GPT lowers it to $205.87\,\mathrm{mm}$. For GVHMR with estimated intrinsics, HMR-GPT reduces W-MPJPE$_{100}$ and RTE relative to HTD-Refine by $53.8\%$ and $55.2\%$ on EMDB-2 and by $34.6\%$ and $41.5\%$ on RICH (Table~\ref{tab:motion}(b)).\par\endgroup

\para{Motion Accuracy and Foot Contact.}Compared with raw estimates, HMR-GPT reduces jitter, floating, and penetration by $67.0\%$, $30.7\%$, and $38.0\%$ on average. With ground-truth intrinsics on EMDB-2, HMR-GPT and HTD-Refine differ by less than $4\,\mathrm{mm}$ on both GVHMR joint metrics. HMR-GPT nevertheless reduces floating and penetration by $82.4\%$ and $66.1\%$ relative to HTD-Refine. Windowed alignment absorbs vertical offsets that remain visible in the contact metrics.

\para{Comparison with Prior Methods.}\phantomsection\label{sec:exp_emdb_literature}In Table~\ref{tab:emdb_literature}, GravHMR refined by HMR-GPT achieves the lowest WA-MPJPE$_{100}$, W-MPJPE$_{100}$, RTE, and jitter. GVHMR and PromptHMR-Video tie for the lowest foot skating error at $3.5\,\mathrm{mm/frame}$.

\begin{table}[!t]
  \centering
  \caption{\textbf{Agent and component ablations on EMDB-2.} Raw predictions and the full method repeat the GVHMR rows from Table~\ref{tab:motion}(a). \textbf{Bold} and \underline{underline} denote best and second-best results.}
  \label{tab:agent_ablation}
  \begingroup
  \setlength{\tabcolsep}{2.1pt}
  \renewcommand{\arraystretch}{1.18}
  \resizebox{\linewidth}{!}{%
  \begin{tabular}{@{}lrrrrrrr@{}}
    \toprule
    Method & W & WA & RTE & FS & Jit. & Float & Pen. \\
    \midrule
    GVHMR (Raw) & 280.27 & 111.87 & 2.079 & \textbf{3.62} & 16.44 & 738.06 & \underline{129.33} \\
    Ours w/o agent & \underline{212.81} & \underline{76.35} & 1.536 & 5.47 & \underline{5.47} & \underline{231.43} & 315.11 \\
    \midrule[0.35pt]
    w/o Semantic constraints & 303.35 & 106.00 & 1.476 & 10.54 & 7.83 & 835.30 & 145.88 \\
    w/o Parameter selection & 255.49 & 102.90 & \underline{1.411} & 10.49 & 8.21 & 908.94 & 150.16 \\
    w/o Adaptive segmentation & 260.14 & 95.64 & 1.544 & 6.98 & 6.88 & 556.54 & 146.41 \\
    w/o Segment-wise selection & 226.67 & 86.45 & 1.457 & 7.07 & 6.19 & 553.19 & 150.63 \\
    \midrule[0.35pt]
    \rowcolor{hmrrow}\textbf{HMR-GPT} & \textbf{181.43} & \textbf{65.56} & \textbf{1.181} & \underline{3.93} & \textbf{4.80} & \textbf{219.13} & \textbf{60.87} \\
    \bottomrule
  \end{tabular}%
  }
  \endgroup
\end{table}

\subsection{Occlusion Refinement}
\label{sec:exp_occlusion}

On \mbox{3DPW}~\cite{vonmarcard20183dpw}, we evaluate local pose over the prescribed frame ranges of six \mbox{3DPW-PC} sequences~\cite{sun2021romp,khirodkar2022ochmr} and on 23 \mbox{3DPW-OC} sequences~\cite{kocabas2021pare,zhu2024dpmesh}. We evaluate world motion and foot contact on 13 EMDB-2 sequences and 30 RICH views spanning four occlusion types (Fig.~\ref{fig:occ_qual}). RGB-only uses video alone. Calib.\ provides intrinsics and relative camera rotations (identity on RICH), without translation. For paired \mbox{EMDB-2} runs, GT~$K$ provides intrinsics only, with camera motion estimated as in Table~\ref{tab:motion}(a).

\para{3DPW-PC and 3DPW-OC.}HMR-GPT reduces GVHMR's MPJPE by $31.4$--$32.6\%$ on 3DPW-PC and $11.5$--$12.0\%$ on 3DPW-OC, achieving the lowest PA-MPJPE, MPJPE, and PVE in both camera settings (Table~\ref{tab:occlusion_3dpw}).

\para{EMDB-2 and RICH.}On both occlusion subsets, HMR-GPT reduces RTE and jitter for all three estimators under both camera settings. GravHMR with HMR-GPT achieves the lowest W-MPJPE$_{100}$ in each case (Table~\ref{tab:occ_world}).

\setlength{\parskip}{0.17em plus 0.03em}
\setlength{\baselineskip}{12pt}
\subsection{Ablation Study}
\label{sec:exp_ablation}

\para{Experimental Design.}All variants use the same GVHMR predictions, ground-truth intrinsics, and TRAM camera poses on EMDB-2. The fixed pipeline uses preset calibration and contact rules and optimizes root translation over the full sequence. Four agent variants test the roles of visual evidence, parameter selection, adaptive intervals, and local candidate selection (Appendix~\ref{sec:app_fixed}). The first uses only anonymized numerical summaries and fixed solver settings.

\begin{samepage}
\para{Role of the Agent.}HMR-GPT improves all seven metrics over the fixed pipeline. Raw GVHMR retains the lowest foot skating error (Table~\ref{tab:agent_ablation}). We tuned the fixed pipeline separately, but did not tune individual component ablations. The fixed pipeline ranks second on both joint errors, jitter, and floating, yet produces the most penetration. Windowed joint alignment can mask a persistent error in support height.\par
\end{samepage}

\begin{samepage}
\para{Component Ablations.}The variant limited to numerical summaries has the largest joint errors and foot skating among the four ablations. On a moving skateboard, for example, locking a foot to the ground erases genuine motion. Unlocking every parameter yields the most floating, while fixed windows yield the largest RTE. Selecting one candidate per video gives the lowest joint errors among the four variants, but a rollback then discards useful edits elsewhere in the video.

\par\end{samepage}

\section{Limitations and Future Work}
\label{sec:limitations}

Prolonged occlusion and low parallax leave limb depth and scene scale ambiguous (Appendix~\ref{sec:app_failure}). Sparse multi-view cues or stronger motion priors may help. Repeated runs can also yield different intervals and candidate choices. Comparing fixed-script reruns with independent plans would isolate the effect of planning variability.

Better trajectories do not always improve foot contact. GVHMR's foot skating increases slightly on EMDB-2 under both camera settings (Table~\ref{tab:motion}), and DuoMo retains the lowest skating error on the RICH occlusion subset (Table~\ref{tab:occ_world}). Contact weights could adapt to the support state. To reduce replay costs on long videos, the agent could reuse unchanged reconstructions and focus on intervals where candidates diverge.

\section{Conclusion}
\label{sec:conclusion}

HMR-GPT refines monocular motion by selecting which parameters to change, when to change them, and which edits the video supports. Across three estimators and both camera settings on EMDB-2 and RICH, segment-wise verification and constrained optimization improve world-space joint accuracy, root trajectories, and motion smoothness. HMR-GPT also improves local pose accuracy on 3DPW-PC and 3DPW-OC.

\bibliographystyle{IEEEtranN}
\bibliography{references}
\flushcolsend

\clearpage
\raggedcolsend
\raggedend
\appendix
\titleformat{\section}{\large\bfseries\raggedright}{Appendix \Alph{section}}{0.55em}{}
\renewcommand{\thetable}{A\arabic{table}}
\renewcommand{\theHtable}{A\arabic{table}}
\setcounter{table}{0}
\renewcommand{\theequation}{A\arabic{equation}}
\renewcommand{\theHequation}{app.\arabic{equation}}
\setcounter{equation}{0}

\renewcommand{\thefigure}{A\arabic{figure}}
\renewcommand{\theHfigure}{app.\arabic{figure}}
\setcounter{figure}{0}
\twocolumn[{%
  \section{Local Pose Refinement Under Occlusion}
  \label{sec:app_occ}
  \begin{minipage}{\textwidth}
  \centering
  \includegraphics[width=\linewidth]{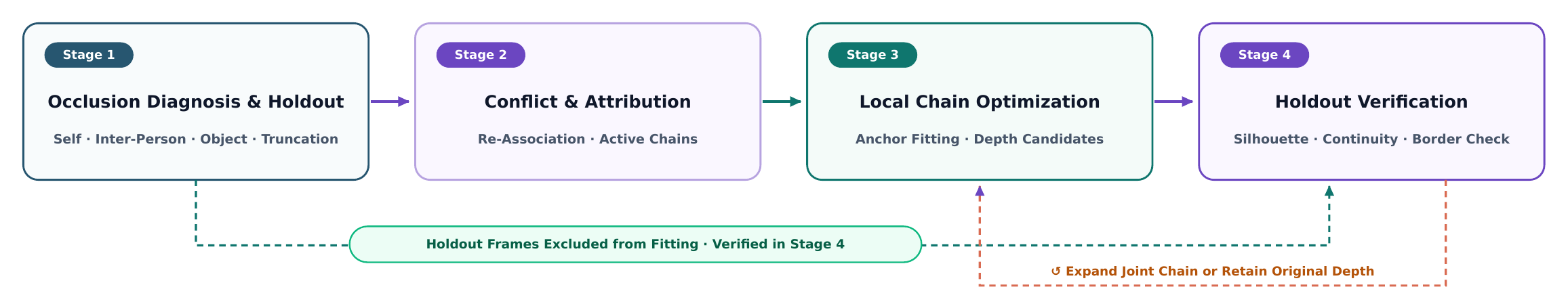}
  \captionof{figure}{\textbf{Occlusion refinement and verification.} The agent identifies the occlusion type and sets aside verification frames before fitting. If the edited limb fails the checks on those frames, the agent can expand the active chain or retain the original depth.}
  \label{fig:app_occ_loop}
  \end{minipage}
}]
\raggedbottom
\noindent Occlusion can corrupt a 2D observation, a 3D pose, or both. The agent invokes the four stages in Fig.~\ref{fig:app_occ_loop} only when the observations conflict. Each stage updates the refinement plan in Eq.~\eqref{eq:plan}.

\para{Occlusion Identification and Error Attribution (Stages~1--2).}The agent first tracks the torso and limbs across the occlusion directly in the source video, identifying four occlusion sources---self-occlusion, person--person occlusion, object occlusion, and image boundary truncation---while recording pre-occlusion pose, visible in-frame cues, and post-reappearance motion trends, and designating holdout frames excluded from fitting. The initial mesh is then reprojected onto the source frames and compared against 2D keypoints and person masks. If only 2D detections are corrupted (e.g., cross-person mismatches or spurious snapping to the image border), conflicting observations are excluded and the 3D pose is preserved. If track breaks or ID switches occur, person trajectories are re-associated first. Affected kinematic chains are unlocked only when errors have propagated into the 3D pose.

\para{Differentiated Constraints and Anchor Solving Across Four Occlusion Types (Stage~3).}Using non-holdout observations and cross-frame feature tracking, the solver computes 2D joint projection offsets at reliable anchor frames, interpolates those offsets along continuous motion while decaying them smoothly to zero at both reliable boundaries, and fits only the affected kinematic chain per frame (Appendix~\ref{sec:app_arm_fit}). The agent applies tailored strategies across the four occlusion categories: (1)~\textbf{Self-occlusion} tracks still-visible portions along the ipsilateral chain and verifies handedness from post-reappearance motion, unlocking upstream joints only if adjacent bone segments remain misaligned with the silhouette after distal correction, and generating retain-depth, nearer, and farther candidates under depth ambiguity; (2)~\textbf{Person--person occlusion} solves each individual first and then performs joint conflict resolution under the shared camera strictly on joints with ownership or depth-order conflicts, tracing ownership back from post-separation motion; (3)~\textbf{Object occlusion} bounds limb motion using disappearance and reappearance edges on the occluder and applies human--object relative motion constraints across contact initiation, maintenance, and release only when sustained contact is visually confirmed, smoothly releasing constraints upon separation; (4)~\textbf{Image boundary truncation} distinguishes genuine visible endpoints from border-snapped false detections when limbs exit the frame, masks out corrupted 2D observations along the image edge, and combines pre-/post-exit full poses, visible proximal limb trends, and action semantics (such as gait or arm swing) to keep out-of-frame kinematic chains outside the viewport boundary while smoothly bridging between fully visible boundary anchors.

\para{Holdout Verification, Composition, and Conservative Rollback (Stage~4).}Verification prioritizes holdout frames, limb reappearance frames, person-separation frames, and re-entry frames to inspect ipsilateral continuity, occlusion depth ordering, contact boundaries, image-border crossing locations, and joint velocity/acceleration smoothness across boundary keyframes. When different candidates receive independent visual support on distinct limbs or root trajectories, verified components can be composed per body part and re-checked jointly on the same source frames. Whenever projection differences cannot uniquely resolve depth, limbs remain out of frame too long without pre-/post-exit motion support, or the iteration budget expires, only strongly supported components are committed and all others revert to the initial estimate.

\para{Composition of Occlusion Benchmarks.}For 3DPW-PC (Table~\ref{tab:occlusion_3dpw}), we process and score only the six person--person occlusion clips specified by Sun et al.~\cite{sun2021romp}. The 23 3DPW-OC sequences feature occlusion by stationary or handheld objects. For world motion and foot contact (Table~\ref{tab:occ_world}), we select 13 EMDB-2 sequences and 30 static RICH views with substantial occlusion. Together, these subsets cover self-occlusion, person--person occlusion, object occlusion, and truncation at the image boundary.

\section{Agent-Guided Scene Calibration}
\label{sec:app_calib}

Whether a given landmark can support camera tracking, heading verification, or metric scale recovery depends on the visual cues present in the video. The agent assesses these roles separately so downstream solvers can exploit reliable camera rotation while independently evaluating whether translation scale is trustworthy.

\para{Selecting Scene References.}When calibrated parameters are available, we adopt them directly. When camera motion must be estimated, the agent masks out pedestrians and moving objects and verifies whether the same static structures remain identifiable across occlusions. Geometric tools return camera poses and background correspondences, from which the agent judges parameter reliability using spatial track distribution and parallax. Distant backgrounds reliably constrain rotation, whereas low parallax leaves translation scale ambiguous. If camera orientation jumps abruptly during heavy occlusion, the agent inspects landmarks before and after the occlusion, confirms tracking loss, and reconstructs piecewise camera references so tracking errors are not mistaken for human turns.

\para{Metric Scale Recovery.}The agent identifies supporting feet and their actual contact surfaces across multiple reliable footfalls. At each instant, the solver estimates camera-to-surface distance from both the metric human body and the scene reconstruction, recovering scale from their ratio. When estimates disagree across footfalls, the agent first checks for elevation changes in the support surface (such as stairs or slopes) so real vertical transitions are not misattributed to scale drift.

\para{Landmark-Based Scale Calibration.}When subject stature is uncertain, feet remain occluded, or footfall scale estimates are unstable, the agent verifies the physical dimensions and measurement endpoints of fixed scene structures. The solver calibrates scale via the ratio of physical to reconstructed 3D length. When only a dimensional range is known, held-out landmarks or footfall positions adjudicate among multiple scale candidates. Even landmarks of unknown size remain valuable for verifying when and on which side the subject passes them.

\section{Joint Verification of World Trajectory and Support Contact}
\label{sec:app_world}

\para{Comparing Heading Candidates.}The rotational discrepancy between the scene camera and baseline camera yields a slowly varying heading correction curve, while subject motion relative to scene landmarks determines the segments over which it applies. Starting from a shared origin and preserving per-step lengths, the solver replays global and piecewise heading candidates alongside the baseline. Even when global and piecewise candidates arrive at similar endpoints, intermediate turn timings and subsequent landmark passages clearly distinguish them. When only endpoint evidence exists, the agent retains original displacements over indistinguishable intermediate segments.

\para{Joint Check of Root Motion and Foot Contact.}Both root elevation and leg articulation alter foot sole height. By comparing both feet and the pelvis relative to local support elevation across multiple footfalls, the agent separates whole-body vertical drift from unilateral pose errors. After composing selected root motion and local poses, the solver reconstructs body meshes and checks whether supporting feet remain grounded while genuine foot lifts and airborne phases are preserved. For moving supports, verification measures foot slip relative to the support rather than static ground. If a local contact edit disrupts downstream landmark alignment, the agent revisits the conflicting root displacement while retaining verified local poses.

\section{Identifiability Boundaries of Monocular Observations}
\label{sec:app_failure}

The verification decisions above require video evidence capable of distinguishing competing candidates. Pre- and post-occlusion poses constrain limb motion trends, yet may not uniquely determine depth during occlusion. Similarly, low-parallax backgrounds often suffice for camera rotation while leaving translation scale ambiguous, and rapid camera motion or non-rigid occluders can break cross-frame correspondences. In such cases, the agent isolates the uncertainty to the affected component and interval---retaining its initial prediction---while still committing independently verified edits elsewhere.

\section{Implementation of Agent and Component Ablations}
\label{sec:app_fixed}

\para{Fully Automated Pipeline (\texttt{Ours w/o agent}).}The fully automated baseline in Table~\ref{tab:agent_ablation} never invokes the agent. All 25 sequences are processed on an NVIDIA~A10 in 9 batches (3 videos each for the first 8 batches and 1 video for the last), solved independently using identical fixed step ordering, parameters, and thresholds. The script down-weights outlier 2D observations using confidence and discrepancy between two keypoint detectors and aligns TRAM's vertical axis with video-estimated gravity.

Using ground-truth intrinsics, TRAM-estimated extrinsics, and fixed body shape, the script runs HTD-Refine's~\cite{wei2026htdrefine} camera alignment, scale calibration, and motion optimization with iteration caps of 500, 1,500, and 1,500 steps, respectively. After aligning the first 30 frames to the raw world frame, it jointly solves per-frame root translation corrections over the full sequence using GVHMR stationary-contact deltas and heading-corrected raw step displacements as soft constraints. The objective penalizes supporting-foot slip, excessive correction magnitude, and second-order finite differences via 4 rounds of iteratively reweighted least squares.

Support states are detected from foot velocity, stationarity probability, and foot-relative-to-pelvis motion, disabling ground locking on feet suspected to travel with a moving support. End-effector inverse kinematics~\cite{shen2024gvhmr} then modulates correction strength per kinematic chain based on end-effector speed and offset. Background points are retriangulated with updated cameras to adjust root height only where nearby background points reliably fit a local support plane, followed by a single fixed-strength smoothing pass.

\para{Fixed Rules vs.\ Segment-Wise Rollback.}Fixed rules determine corrections from sequence-wide geometric residuals and contact statistics; even when local residuals drop, the resulting trajectory can still contradict landmark passage order or relative motion against a moving support. The full method locates conflicting intervals through replay and traces them back to the responsible stage: if an error originates from pre-optimization trajectory edits, reliable displacement components are restored and re-solved; if it originates from post-optimization contact locking, only that segment's contact edit is rolled back while preserving verified trajectories and poses (Appendix~\ref{sec:app_skate}).

\para{Shared Setup Across Component Ablations.}All four component ablations run on the same 25 videos with agent planning and full-sequence per-frame numeric observations. Except for \texttt{w/o Semantic constraints}, all three remaining variants inspect a 24-frame source contact sheet during planning; \texttt{w/o Parameter selection} and \texttt{w/o Adaptive segmentation} additionally inspect 12-frame overlays during verification comparing raw predictions, metric trajectories, and contact-refined reprojections on identical source frames. The program enforces Eq.~\eqref{eq:plan} for editable parameters and intervals, generates heading and translation candidates on an NVIDIA~A10, performs 1,500-step fixed-shape temporal optimization, generates stationary-root, end-effector IK, and support-height candidates, and applies one final smoothing pass after selection.

\para{w/o Semantic Constraints.}The agent never views images, videos, reprojection overlays, or rendered replays during planning or verification, nor does it receive original video names, scene descriptions, or action labels. Fixed rules filter observations, construct constraints, and generate candidate configurations $\Phi_k$ with support mode fixed to automatic detection; the agent cannot edit scripts, residual weights, perturbation magnitudes, thresholds, or filter widths. During planning, the program summarizes confidences, reprojection errors, heading/translation residuals, and contact statistics every 45 frames. From these anonymized numbers, the agent specifies intervals $\mathcal{I}_k$ at arbitrary frames and unlocks per-segment parameters $\Theta_k^{\mathrm{opt}}$; after candidate costs are returned, it submits only segment-wise choices $D_k$ (including retaining raw predictions) without altering registered scopes.

\para{w/o Parameter Selection.}Body parameter selection $\Theta_k^{\mathrm{opt}}$ is disabled while retaining visual inspection, support-mode specification, adaptive segmentation, and segment-wise selection. Over every editable interval, the solver jointly unlocks all $3+3+63=69$ per-frame degrees of freedom (root translation, root orientation, and local joint rotations), allowing each segment only to retain the raw prediction or adopt a jointly optimized candidate.

\para{w/o Adaptive Segmentation.}Each video is partitioned from frame~0 into non-overlapping 45-frame ($1.5\,\mathrm{s}$) intervals, keeping trailing segments shorter than 45 frames. Across these 970 fixed intervals, the agent selects editable parameters and verifies candidates without modifying interval boundaries.

\para{w/o Segment-Wise Candidate Selection.}The agent retains adaptive segmentation and parameter selection but is excluded from verification. Over the full sequence, the program computes normalized reprojection error, pelvis trajectory residual, foot contact error, second-order joint differences, and parameter delta magnitude, combining them with weights $0.35$, $0.30$, $0.15$, $0.10$, and $0.10$ (renormalizing over available terms if any observation is missing). A single lowest-cost candidate is selected per video, disallowing segment-wise stitching or local rollback.

\setlength{\parskip}{0.4em plus 0.03em}
\section{Geometric Tools and Optimization Objectives Invoked by the Agent}
\label{sec:app_tools}

The same geometric operator can serve distinct refinement plans. Table~\ref{tab:app_tools} summarizes the computations invoked by each agent decision. Below, we illustrate the complete mapping from visual observations to motion parameters using the partner-dancing (Appendix~\ref{sec:app_dance}) and skateboarding (Appendix~\ref{sec:app_skate}) sequences.

\para{Scope of Parameters.}All videos share the same library of geometric operators. Based on visual observations and support relations, the agent sets per-candidate residual weights, perturbation magnitudes, thresholds, and local filter widths (Appendices~\ref{sec:app_arm_fit}--\ref{sec:app_contact_fit}). Each candidate configuration $\phi_{k,j}$ remains fixed while the solver computes per-frame weights, scales, and motion increments from observations; final temporal smoothing uses identical settings across all videos (Appendix~\ref{sec:app_final_smooth}).

\begin{table}[!t]
  \centering
  \caption{\textbf{Agent decisions and geometric computations.} The agent selects observations and constraints and configures candidates in scripts; low-level tools compute motions and verification metrics from these inputs.}
  \label{tab:app_tools}
  \begingroup
  \footnotesize
  \setlength{\tabcolsep}{2.5pt}
  \renewcommand{\arraystretch}{1.13}
  \begin{tabular}{@{}>{\RaggedRight\arraybackslash}p{0.18\linewidth}>{\RaggedRight\arraybackslash}p{0.31\linewidth}>{\RaggedRight\arraybackslash}p{\dimexpr0.51\linewidth-10pt\relax}@{}}
    \toprule
    \textbf{Task} & \textbf{Agent Choices} & \textbf{Computation and Outputs} \\
    \midrule
    Identity & Target person, handedness, visible frames &
    Extract per-person masks/keypoints via SAM~2 and ViTPose; re-associate tracks by source frame. \\
    Local pose & Anchor frames, joint chain, depth hypotheses, weights &
    Estimate local rotation deltas via forward kinematics and bounded nonlinear least squares. \\
    \midrule
    Camera pose & Static regions, continuous tracking spans &
    Calibrate focal length and gravity via GeoCalib; recover camera poses via COLMAP or ViPE. \\
    Scene scale & Supporting foot, support plane, or sized landmark &
    Fit local planes with RANSAC; recover metric scale from contact-distance or landmark-length ratios. \\
    Root motion & Reliable spans, displacement hypotheses, smoothing &
    Transform pelvis coordinates to metric trajectories or integrate weighted smoothed heading deltas. \\
    \midrule
    Temporal fit & Visible joints and reliable camera motion &
    Fix body shape; minimize HTD-Refine projection, velocity, and acceleration losses via Adam. \\
    Foot contact & Support surface, stance side, editable chain, tolerance &
    Estimate root translation increments from stationary points; solve end-effector IK via CCD. \\
    Verification & Holdout frames, downstream landmarks, protected DoFs &
    Re-integrate and rebuild meshes; return reprojection error, landmark timings, and sole clearances. \\
    \bottomrule
  \end{tabular}
  \endgroup
\end{table}

\subsection{Local Joint Fitting Under Occlusion}
\label{sec:app_arm_fit}

The agent selects anchor frames where the ipsilateral wrist is clearly visible and records the 2D offset between observed and initial projected wrist coordinates. Outside the refinement interval, adjacent reliable frames retain their original projections; a piecewise cubic Hermite interpolating polynomial (PCHIP) interpolates per-frame offsets, which are added to the initial projection to obtain wrist targets $\mathbf{u}_t^\star$. Holdout frames are excluded from interpolation.

Let $\boldsymbol{\delta}=(\boldsymbol{\delta}_s,\boldsymbol{\delta}_e)$ denote axis-angle rotation increments for the shoulder and elbow. Right-multiplying these increments onto the raw local rotations and applying SMPL-X forward kinematics and camera projection yields wrist and elbow image coordinates $\mathbf{u}_w,\mathbf{u}_e$. Let $\Delta\mathbf{u}_e$ be the elbow projection shift and $\Delta z_{ws}$ the change in wrist-to-shoulder relative depth (in meters). Dropping the frame index, each frame minimizes
\begin{equation}
  \begin{aligned}
    E_{\mathrm{arm}}(\boldsymbol{\delta})
      ={}& \|\mathbf{u}_w-\mathbf{u}^\star\|_2^2
          + \lambda_e^2\|\Delta\mathbf{u}_e\|_2^2 \\
       &+ \lambda_z^2(\Delta z_{ws}-b)^2 \\
       &+ \lambda_r^2\|\boldsymbol{\delta}\|_2^2
          + \rho^2\|\boldsymbol{\delta}_s\|_2^2 .
  \end{aligned}
  \label{eq:arm_fit}
\end{equation}
\para{Partner-Dancing Candidate Configurations.}Because the wrist projection deviates from the visible cuff while the shoulder still agrees with the silhouette, the agent first sets a large shoulder penalty $\rho$ to concentrate adjustments at the elbow. To test joint shoulder--elbow fitting, it then relaxes $\rho$ and varies the relative depth bias $b$ to compare depth-preserving, nearer, and farther hypotheses, tapering $b$ smoothly to zero at both interval boundaries. Candidate selection follows holdout reprojection error and shoulder--elbow continuity (Table~\ref{tab:app_wrist}).

\para{Shared Settings Within a Candidate Group.}All candidates share $\lambda_e$, $\lambda_z$, and $\lambda_r$ governing elbow drift, relative depth residual, and rotation increment regularization. Starting from the raw pose, the solver minimizes Eq.~\eqref{eq:arm_fit} per frame using trust-region reflective optimization with bounded joint-angle increments and capped residual evaluations.

\subsection{Metric Root Translation and Heading Drift}

\para{Support-Plane Scale Calibration.}The agent selects frames with unambiguous support relations and reliable background tracking. For valid frame--foot pairs $(t,f)\in\mathcal{S}$, let $h_t>0$ denote the normal distance from camera to local pavement in the scene reconstruction, $d_{tf}$ the camera-to-sole normal distance from the metric human body, and $b_{tf}$ the height of the support surface above the pavement. Taking the median across footfalls is equivalent to
\begin{equation}
  s^\star=\underset{s>0}{\arg\min}
    \sum_{(t,f)\in\mathcal{S}}
    \left|s-\frac{d_{tf}+b_{tf}}{h_t}\right|.
  \label{eq:support_scale}
\end{equation}
\para{Skateboard Support Estimation.}The agent determines from relative motion whether each foot rests on the pavement or on the board. For on-board feet, it estimates deck elevation $b_{tf}$ above pavement from visible sole, deck edge, and wheel geometry. The script sorts foot mesh vertices along the support normal, samples representative sole vertices closest to the surface, and computes scale via Eq.~\eqref{eq:support_scale}, falling back to landmark scale calibration (Appendix~\ref{sec:app_calib}) if contacts are scarce.

\para{Recovering Root Translation from Pelvis.}After aligning scene axes to world space, the initial camera center $\mathbf{C}_0$ is anchored from the frame-0 horizontal pelvis position and camera height above ground. Let $\bar{\mathbf{C}}_t$ denote unscaled camera centers, $\mathbf{R}_t^{c\to w}$ camera-to-world rotation, $\mathbf{p}_t^c$ camera-space pelvis position, and $\mathbf{o}_\beta$ the fixed-shape pelvis-to-root offset. World-space root translation is then
\begin{equation}
  \begin{aligned}
    \mathbf{C}_t &= \mathbf{C}_0+s^\star
      (\bar{\mathbf{C}}_t-\bar{\mathbf{C}}_0),\\
    \hat{\mathbf{t}}_t^{\,w} &=
      \mathbf{R}_t^{c\to w}\mathbf{p}_t^c+\mathbf{C}_t-\mathbf{o}_\beta .
  \end{aligned}
  \label{eq:metric_root}
\end{equation}
Only translation components supported by scene evidence are accepted; if scale perturbation reverses perceived proximity relations, the raw displacement along that direction is retained.

\para{Heading-Only Refinement.}Let $a_i$ be the phase-unwrapped heading difference from Eq.~\eqref{eq:yaw_diff}, and let $w_i$ be determined by background inlier count and image spatial coverage. Over a reliably tracked span $\mathcal{I}$, the solver computes a local Gaussian-weighted least-squares estimate with kernel $G_\sigma$:
\begin{equation}
  m_t=\underset{m}{\arg\min}\,
   \sum_{i\in\mathcal{I}}G_\sigma(t-i)\,w_i(a_i-m)^2 .
  \label{eq:slow_yaw}
\end{equation}
The slowly varying heading drift relative to reference frame $t_0$ is $m_t-m_{t_0}$. Landmark ordering and turn timings select the segments where this drift applies, after which Eq.~\eqref{eq:yaw_integ} rotates and accumulates the original step vectors. Whenever Eq.~\eqref{eq:metric_root} is accepted for horizontal translation, heading integration over that span is skipped.

\para{Skateboard Heading Configuration.}The agent identifies candidate segments from turns and landmarks. The script quantifies tracking quality from background inlier count and the shorter side of the inlier bounding box, normalizing, clipping, and multiplying the two to obtain per-frame weights $w_i$ so sparse or spatially clustered tracks contribute less. A wider Gaussian kernel produces the global slow-drift candidate, whereas a narrower kernel preserves local variations for the piecewise candidate; thresholding smoothed drift magnitude relative to frame~0 produces a binary mask that is smoothed and multiplied framewise with the drift curve for smooth boundary blending before re-referencing to frame~0.

\subsection{Support Constraints and Foot Refinement}
\label{sec:app_contact_fit}

\para{Stationary-Contact Root Constraint.}After HTD-Refine~\cite{wei2026htdrefine}, residual world displacements of ground-stationary end effectors reveal root motion drift. Following GVHMR's~\cite{shen2024gvhmr} contact probabilities, joints among ankles, feet, and wrists exceeding the stationarity threshold form $\mathcal{J}_t$, with softmax-normalized logit weights $w_{tj}$. Denoting joint $j$'s world displacement from frame $t$ to $t+1$ by $\Delta\mathbf{X}_{tj}$, the per-step root translation increment is
\begin{equation}
  \begin{aligned}
    \mathbf{d}_t^\star
     &= \underset{\mathbf{d}}{\arg\min}
         \sum_{j\in\mathcal{J}_t} w_{tj}
         \|\Delta\mathbf{X}_{tj}+\mathbf{d}\|_2^2 \\
     &= -\sum_{j\in\mathcal{J}_t}w_{tj}\Delta\mathbf{X}_{tj}.
  \end{aligned}
  \label{eq:static_step}
\end{equation}
When $\mathcal{J}_t=\varnothing$, the raw step is preserved. Corrected root displacements are integrated from frame~0, horizontally smoothed while preserving scene-calibrated elevation, and followed by cyclic coordinate descent (CCD) inverse kinematics interpolating end-effector targets with prior-frame stationarity weights under a per-chain iteration cap. Whenever end effectors ride on a moving support, the agent rolls back ground-stationarity edits over that interval to preserve support-carried displacement.

\para{Root Elevation.}Let $e_{tf}$ denote sole height minus local support surface height. The agent maps stance and visibility judgments into contact weights $q_{tf}$ (zero for swing feet) and estimates the shared root height increment per supported frame:
\begin{equation}
  \Delta h_t^\star=\underset{u}{\arg\min}
    \sum_{f\in\{L,R\}}q_{tf}(e_{tf}+u)^2 .
  \label{eq:root_height}
\end{equation}
In the skateboarding sequence, when board contact is clear yet ankle visibility is poor, that foot's weight is reduced; as the left foot mounts the board with an anomalous offset, root height is estimated solely from the pavement-grounded right foot, linearly interpolated across unsupported frames, Gaussian-smoothed, and re-evaluated after mesh reconstruction.

\para{Unilateral Leg Chain.}To protect an already grounded foot, the agent fixes root motion and the stance leg while unlocking only the anomalous hip, knee, and ankle. Taking the mean of the lowest sole vertices as end effector with small-angle Jacobian $\mathbf{J}_t\in\mathbb{R}^{3\times 9}$, updated vertical residual $e_t$ (meters), cosine boundary blend weight $r_t$, and vertical tolerance $\epsilon$, the target vertical shift along $\mathbf{g}$ and damped rotation increment are
\begin{equation}
  \begin{aligned}
    v_t &=-r_t\,\operatorname{sgn}(e_t)
      \max(|e_t|-\epsilon,0),\\
    \boldsymbol{\delta}_t^\star
      &=\underset{\boldsymbol{\delta}}{\arg\min}
      \bigl(\|\mathbf{D}\mathbf{J}_t\boldsymbol{\delta}-v_t\mathbf{g}\|_2^2
        +\mu\|\boldsymbol{\delta}\|_2^2\bigr).
  \end{aligned}
  \label{eq:leg_fit}
\end{equation}
\para{Skateboard Leg-Chain Configuration.}Guided by weight-transfer events, $r_t$ ramps the correction in and out smoothly, correcting only residual magnitudes exceeding $\epsilon$. Weight matrix $\mathbf{D}$ emphasizes vertical residuals while damping $\mu\|\boldsymbol{\delta}\|_2^2$ curbs excessive rotation. Rotation increments are Gaussian-smoothed, amplitude-clipped per joint, and mapped to parent joint frames; sole clearances and knee/ankle reprojection errors across candidate strengths are reported in Appendix~\ref{sec:app_skate}.

\subsection{Fixed-Strength Temporal Smoothing}
\label{sec:app_final_smooth}

After candidate composition, one fixed-strength smoothing pass is applied per identity and continuous shot, independently of local candidate filters. For each component sequence $\mathbf{x}_t$, a banded linear system solves
\begin{equation}
  \underset{\mathbf{y}}{\min}\;
   \sum_t w_t\|\mathbf{y}_t-\mathbf{x}_t\|_2^2
   +\lambda\sum_t\|\Delta^3\mathbf{y}_t\|_2^2 ,
  \label{eq:fixed_smooth}
\end{equation}
where $\Delta^3$ denotes the third-order forward difference. Protected frames receive higher fidelity weights $w_t$ and are restored exactly after solving. Smoothing strength $\lambda$ is set per component and coordinate frame and kept identical across all videos. Rotations are smoothed as sign-continuous unit quaternions and renormalized; when camera rotation estimates are available, camera-space root motion is factored out of camera rotation prior to smoothing and transformed back afterward.

\subsection{Segment-Wise Decision Records}
\label{sec:app_decisions}

Every edit is logged by video, identity, continuous shot, and inclusive source-frame interval. During verification, the agent audits updated components against $\mathcal{P}_k$ and $\phi_{k,j}$ and records supporting or rollback source frames in $D_k$.

\noindent\begin{minipage}{\columnwidth}
  \footnotesize
  \setlength{\tabcolsep}{2.5pt}
  \renewcommand{\arraystretch}{1.14}
  \begin{tabular}{@{}>{\RaggedRight\arraybackslash}p{0.23\linewidth}>{\RaggedRight\arraybackslash}p{0.24\linewidth}>{\RaggedRight\arraybackslash}p{\dimexpr0.53\linewidth-10pt\relax}@{}}
    \toprule
    \textbf{Record} & \textbf{Source} & \textbf{Primary Fields} \\
    \midrule
    Obs.\ $\mathcal{O}_k$ & Detection \& tracking & Source frames, person/landmark IDs, keypoints, confidences, occlusion state \\
    Plan $\mathcal{P}_k$ & Agent & Constraints, intervals, editable DoFs, anchors, protected spans, holdouts \\
    Config $\phi_{k,j}$ & Agent script & Candidate ID, geometric hypothesis, residual weights, thresholds, filter widths \\
    Motion $Y_{k,j}$ & Geometric solver & Root translation, root orientation, local joint rotations, fit residuals \\
    Verify obs. & Mesh \& replay & Co-frame reprojection, world paths, landmark timings, sole clearances \\
    Choice $D_k$ & Agent & Intervals, components, chosen candidate, supporting/rollback frames \\
    \bottomrule
  \end{tabular}
\end{minipage}

\setlength{\baselineskip}{12.5pt}
\section{End-to-End Refinement Case Studies}
\label{sec:app_cases}

The two case studies below trace local pose refinement and world trajectory refinement end to end. Each follows the four stages of Section~\ref{sec:overview}; frame intervals are inclusive, source frames are 0-indexed, and left/right refer to the subject's own anatomical sides. The first evaluates local reprojection consistency on holdout frames; the second evaluates full-sequence quantitative metrics.

\subsection{Local Pose Refinement Under Person--Person Occlusion}
\label{sec:app_dance}

\para{Input and Initial Prediction.}We use GVHMR predictions for Frames~60--269 of the 3DPW-PC dance sequence \texttt{courtyard\_dancing\_01}. Subject P0 wears a light green top and dark trousers; P1 wears a light blue top and grey trousers. The two repeatedly exchange foreground/background ordering while turning and swinging their arms.

\para{(1) Constraint and Parameter Selection.}The agent verifies identities from apparel, silhouettes, and cross-occlusion motion continuity. P1 lacks valid predictions on Frames~129--135 and 159--163, receiving new tracker IDs upon each reappearance; the agent links the three fragments into one identity and discards invalid filler values over missing intervals.

At Frame~248, P0's left wrist and P1's right wrist detections lie within $\sim 5\,\mathrm{px}$ (confidences $0.81$ and $0.78$), but overlapping sleeves make ownership ambiguous, so the agent excludes both detections from direct fitting. In the same frame, P0's forward-swinging right wrist remains clearly identifiable. On Frames~251 and 254, its initial projection drifts to the lower-left of the visible cuff while the shoulder matches the silhouette; local optimization therefore unlocks only the right shoulder and right elbow rotations, fixing body shape, root motion, and all other joints.

\para{(2) Adaptive Temporal Segmentation.}Tracing right-wrist motion forward and backward yields the refinement interval Frames~243--262 for P0's right arm. Frames~245, 251, 257, and 260 serve as fitting anchors, while Frames~248 and 254 are held out for verification. Target deltas decay smoothly to zero at both endpoints to preserve continuity with the surrounding swing. P1's left-wrist discrepancy is handled independently over Frames~85--95 with Frames~87, 89, and 92 held out.

\para{(3) Candidate Motion Generation.}The solver generates four candidates via Eq.~\eqref{eq:arm_fit}: (i)~strong shoulder regularization adjusting mainly the elbow; (ii)~joint shoulder--elbow adjustment preserving the initial wrist-to-shoulder relative depth; and (iii--iv)~two depth variants shifting the wrist $\sim 7\,\mathrm{cm}$ closer to or farther from the camera.

\para{(4) Segment-Wise Verification and Selection.}Table~\ref{tab:app_wrist} compares P0's right-wrist reprojection errors on the two holdout frames under the original inference intrinsics. Relaxing mainly the elbow still leaves a $22.12\,\mathrm{px}$ error on Frame~254, whereas joint shoulder--elbow optimization lowers it to $2.38\,\mathrm{px}$.

\par\addvspace{4pt}\noindent\begin{minipage}{\columnwidth}
  \centering
  \captionof{table}{\textbf{Holdout verification of P0's right wrist in \texttt{courtyard\_dancing\_01}.} Errors are in original image pixels; means are computed from unrounded values. The shaded row marks the selected candidate.}
  \label{tab:app_wrist}
  \begingroup
  \footnotesize
  \setlength{\tabcolsep}{2pt}
  \renewcommand{\arraystretch}{1.15}
  \begin{tabular*}{\linewidth}{@{\extracolsep{\fill}}lrrr@{}}
    \toprule
    Candidate & Frame 248 & Frame 254 & Mean$\downarrow$ \\
    \midrule
    Raw prediction & 9.44 & 23.18 & 16.31 \\
    Elbow-dominant edit & 6.19 & 22.12 & 14.16 \\
    \rowcolor{hmrrow}Shoulder--elbow, depth retained & 8.96 & 2.38 & 5.67 \\
    Wrist shifted nearer & 6.05 & 5.05 & 5.55 \\
    Wrist shifted farther & 7.96 & 7.94 & 7.95 \\
    \bottomrule
  \end{tabular*}
  \endgroup
\end{minipage}\par\addvspace{4pt}

Shifting the wrist nearer lowers the mean by $0.12\,\mathrm{px}$ but raises Frame~254 error back to $5.05\,\mathrm{px}$, with neither sustained contact nor independent depth cues supporting the depth shift. The agent therefore adopts the depth-preserving shoulder--elbow candidate, changing wrist-to-shoulder relative depth by under $1\,\mathrm{mm}$ on average while lowering holdout reprojection error from $16.31$ to $5.67\,\mathrm{px}$. P1's left-wrist holdout error similarly drops from $26.7$ to $20.5\,\mathrm{px}$. These figures measure local 2D reprojection consistency under the original inference camera.

\subsection{World Trajectory and Foot Contact Under a Moving Support}
\label{sec:app_skate}

\para{Input and Initial Prediction.}We examine EMDB-2 sequence \nolinkurl{P8_64_outdoor_skateboard} (1,704 frames), in which a moving camera follows the subject mounting a skateboard, gliding, turning back, and dismounting. This case study uses independently recalibrated camera parameters and the corresponding raw GVHMR prediction, reported separately from the ground-truth-intrinsics setting in Table~\ref{tab:agent_ablation}.

\para{(1) Constraint and Parameter Selection.}Across Frames~179, 269, 359, and 444, the subject passes trees, pillars, and benches, yet the raw prediction records only $\sim 0.22\,\mathrm{m}$ of net horizontal displacement over Frames~48--444. Inspecting world trajectory and support reference frames jointly, the agent recognizes that during gliding the feet remain nearly stationary relative to the board while the board moves continuously across the pavement; locking supporting feet to static ground destroys the board-carried displacement.

The agent authorizes trial candidates over world root translation, heading, and support elevation while fixing body shape, protecting gliding displacement, genuine board turns, and post-dismount steps in $\mathcal{M}_k^{\mathrm{keep}}$. The contact reference switches from pavement (pre-mount and post-dismount) to the skateboard deck (during gliding).

\para{(2) Adaptive Temporal Segmentation.}The agent segments the trajectory by landmark passages, board turns, and camera motion (Table~\ref{tab:app_skate_plan}). Ray estimates from the on-board ankle indicate that the subject reaches the turnaround near Frame~965 (reconstructed pelvis furthest around Frame~969), whereas the camera operator turns back around Frame~999, enabling separate handling of subject and camera turns.

\par\addvspace{4pt}\noindent\begin{minipage}{\columnwidth}
  \centering
  \captionof{table}{\textbf{Refinement plan for \nolinkurl{P8_64_outdoor_skateboard}.} World trajectory intervals follow landmarks and turns; left/right foot support spans are determined separately.}
  \label{tab:app_skate_plan}
  \begingroup
  \fontsize{8.2}{10}\selectfont
  \setlength{\tabcolsep}{2pt}
  \renewcommand{\arraystretch}{1.18}
  \begin{tabular}{@{}l>{\RaggedRight\arraybackslash}p{0.323\linewidth}>{\RaggedRight\arraybackslash}p{0.462\linewidth}@{}}
    \toprule
    Frame Span & Visible Event & Refinement Strategy \\
    \midrule
    0--47 & Standing \& mounting & Anchor origin, preserve CoM shift \\
    48--444 & Passing pillars \& benches & Recover glide direction \& scale \\
    445--959 & Gliding to turnaround & Constrain long path via landmarks \\
    960--1031 & Crouching \& turning board & Decouple subject vs.\ camera turn \\
    1032--1080 & Rapid camera pan & Bridge via reliable end backgrounds \\
    1081--1650 & Landmarks reappear & Verify return heading \& scale \\
    1651--1703 & Decelerating \& dismount & Restore ground contact \& stride \\
    \bottomrule
  \end{tabular}
  \endgroup
\end{minipage}\par\addvspace{4pt}

\para{(3) Candidate Motion Generation.}Background tracking recovers camera motion and fits the pavement plane using 8,068 inliers. Combining fixed-shape sole positions with visible wheel and deck geometry yields an estimated deck height of $\sim 9\,\mathrm{cm}$ above the pavement.

Alongside the raw trajectory, the solver estimates slowly varying heading drift via Eq.~\eqref{eq:slow_yaw}, integrates global and piecewise heading candidates via Eq.~\eqref{eq:yaw_integ}, and computes metric-translation candidates via Eqs.~\eqref{eq:support_scale} and~\eqref{eq:metric_root}. Heading refinement alone leaves net displacement through Frame~999 at only $1.15$--$1.18\,\mathrm{m}$. Under the initial deck-height hypothesis, scaling scene size by $-6\%$, $0\%$, and $+6\%$ yields net displacements of $30.99$, $32.85$, and $34.72\,\mathrm{m}$ along $-X$; refining deck height yields a final outbound displacement of $32.44\,\mathrm{m}$.

Table~\ref{tab:app_skate_dx} compares per-segment displacements against visual landmarks: outbound and return signs oppose cleanly, and post-dismount steps already match the video. The agent adopts the scene-supported metric trajectory without stacking redundant heading corrections, then generates HTD-Refine, stationary-root, and end-effector IK candidates.

\par\addvspace{4pt}\noindent\begin{minipage}{\columnwidth}
  \centering
  \captionof{table}{\textbf{World $X$-axis displacement per segment in \nolinkurl{P8_64_outdoor_skateboard}} (in meters). Adjacent segments share boundary frames; signs indicate travel direction.}
  \label{tab:app_skate_dx}
  \begingroup
  \fontsize{8.2}{10}\selectfont
  \setlength{\tabcolsep}{1.7pt}
  \renewcommand{\arraystretch}{1.25}
  \begin{tabular*}{\linewidth}{@{\extracolsep{\fill}}lrrl@{}}
    \toprule
    Frame Span & Raw $\Delta X$ & Refined $\Delta X$ & Scene Observation \\
    \midrule
    48--444 & $+0.08$ & $-13.90$ & Passing trees, pillars, benches \\
    444--672 & $+0.25$ & $-8.49$ & Passing drain \& building facade \\
    672--959 & $+0.55$ & $-10.33$ & Approaching turnaround point \\
    1081--1356 & $-0.83$ & $+10.23$ & Outbound facade reappears \\
    1356--1650 & $-0.16$ & $+9.56$ & Passing benches again \\
    1651--1703 & $+0.84$ & $+0.82$ & Normal post-dismount stride \\
    \bottomrule
  \end{tabular*}
  \endgroup
\end{minipage}\par\addvspace{4pt}

\newpage
\para{(4) Verification and Selective Rollback.}Inspecting replays and landmark ordering, the agent observes that net displacement through Frame~999 is $32.82\,\mathrm{m}$ after HTD-Refine but collapses to $0.71\,\mathrm{m}$ if Eq.~\eqref{eq:static_step} is applied globally. Ground locking is therefore rolled back over gliding segments to preserve board-carried translation, while valid ground-contact edits and leg-chain adjustments are retained during pavement contact and blended across Frames~61--88 and 1656--1669.

During Frames~39--64, the right foot remains on the pavement while the left foot mounts the board. Adjusting root height alone via Eq.~\eqref{eq:root_height} leaves a $21.53\,\mathrm{mm}$ mean absolute height error on the left foot relative to the deck versus only $1.81\,\mathrm{mm}$ on the right foot relative to the pavement. To protect the right foot, the agent unlocks only the left hip, knee, and ankle rotations via Eq.~\eqref{eq:leg_fit}. Smoothly applying a small adjustment across Frames~35--77 lowers left-foot error to $11.20\,\mathrm{mm}$ while keeping right-foot error at $1.82\,\mathrm{mm}$. Left knee and ankle reprojection error increases slightly from $8.64$ to $10.09\,\mathrm{px}$ (versus $12.31\,\mathrm{px}$ for a stronger edit), so the mild candidate is retained. All height errors are measured against the estimated local support surfaces.

\begingroup\spaceskip=0.25em plus 0.20em minus 0.08em\relax
\para{Quantitative Evaluation.}Table~\ref{tab:app_skate_eval} reports full-sequence results after composition and fixed-strength smoothing (Eq.~\eqref{eq:fixed_smooth}). W-MPJPE$_{100}$ and RTE drop by $88.2\%$ and $93.1\%$, respectively, while FS increases from $3.978$ to $4.855\,\mathrm{mm/frame}$. The ground-referenced FS metric does not measure slip relative to the moving deck.\par\endgroup

\par\addvspace{4pt}\noindent\begin{minipage}{\columnwidth}
  \centering
  \captionof{table}{\textbf{Quantitative evaluation on \nolinkurl{P8_64_outdoor_skateboard}} (1,704 frames). Jitter scaling follows Table~\ref{tab:motion}. Lower is better; \textbf{bold} marks the better result.}
  \label{tab:app_skate_eval}
  \begingroup
  \normalsize
  \setlength{\tabcolsep}{3pt}
  \renewcommand{\arraystretch}{1.6}
  \begin{tabular*}{\linewidth}{@{\extracolsep{\fill}}lrr@{}}
    \toprule
    Metric & GVHMR Raw & HMR-GPT \\
    \midrule
    W-MPJPE$_{100}$ (mm) & 1588.47 & \textbf{186.92} \\
    WA-MPJPE$_{100}$ (mm) & 801.67 & \textbf{60.65} \\
    RTE (\%) & 12.290 & \textbf{0.854} \\
    Jitter & 17.722 & \textbf{2.248} \\
    FS (mm/frame) & \textbf{3.978} & 4.855 \\
    \midrule
    PA-MPJPE (mm) & 45.28 & \textbf{40.79} \\
    MPJPE (mm) & 84.13 & \textbf{79.74} \\
    PVE (mm) & 96.89 & \textbf{90.72} \\
    \bottomrule
  \end{tabular*}
  \endgroup
\end{minipage}\par

\end{document}